\documentclass{article}
\usepackage{microtype}
\usepackage{graphicx}
\usepackage{booktabs,array,longtable,multirow}
\usepackage{tikz}
\usetikzlibrary{arrows.meta,positioning}
\usepackage{pgfplots}
\pgfplotsset{compat=1.18}
\usepackage[hypertexnames=false]{hyperref}

\newif\ifreviewdraft
\reviewdrafttrue
\IfFileExists{icml2027.sty}{\usepackage[preprint]{icml2027}}{%
  \ifreviewdraft
    \usepackage{icml2026}
    \PackageWarningNoLine{FactorRoute}{Layout preview uses ICML 2026; install official ICML 2027 style before submission}
  \else
    \PackageError{FactorRoute}{Official icml2027.sty is required}{Install the official ICML 2027 style files.}
  \fi
}
\usepackage{amsmath,amssymb,mathtools,amsthm,bm}
\usepackage{enumitem}
\theoremstyle{plain}
\newtheorem{theorem}{Theorem}[section]

\theoremstyle{definition}
\newtheorem{assumption}[theorem]{Assumption}
\newtheorem{definition}[theorem]{Definition}
\newtheorem{proposition}[theorem]{Proposition}
\theoremstyle{remark}

\newcommand{\E}{\mathbb E}
\newcommand{\Pp}{\mathbb P}
\newcommand{\M}{\mathcal M}
\newcommand{\ind}{\mathbf 1}
\newcommand{\emptysetm}{\varnothing}
\newcommand{\argmin}{\operatorname*{arg\,min}}
\newcommand{\argmax}{\operatorname*{arg\,max}}

\newcommand{\qhat}{\widehat q}

\newcommand{\botm}{\bot}
\newcommand{\cX}{\mathcal X}
\newcommand{\bY}{\mathbf Y}

\newcommand{\Mp}{\mathcal M^{+}}
\newcommand{\eps}{\varepsilon}
\newcommand{\method}{\texorpdfstring{\mbox{\textsc{FactorRoute}}}{FactorRoute}}
\newcommand{\methodF}{\mbox{\textsc{FactorRoute}-F}}
\newcommand{\missingasset}[1]{%
  \ifreviewdraft
    \fbox{\parbox{0.90\linewidth}{\small\centering
      \textbf{Original result file not supplied}\\[2pt]
      \texttt{\detokenize{#1}}\\[2pt]
      Restore the original file before submission.}}%
  \else
    \PackageError{FactorRoute}{Required original result asset missing}{Restore the asset at the path shown in the source.}%
  \fi}
\newcommand{\resultinput}[1]{\IfFileExists{#1}{\input{#1}}{\missingasset{#1}}}
\newcommand{\resulttable}[1]{\IfFileExists{#1}{\resizebox{\textwidth}{!}{\input{#1}}}{\missingasset{#1}}}
\newcommand{\resultfigure}[1]{\IfFileExists{#1}{\includegraphics[width=\textwidth]{#1}}{\missingasset{#1}}}

\icmltitlerunning{FactorRoute: Calibrated LLM Routing}

\begin{document}
	
	\twocolumn[
	\icmltitle{FactorRoute: Cost-Aware Conformal Routing of Large Language Models}
	
	\begin{icmlauthorlist}
		\icmlauthor{Yijia Li}{suibe}
		\icmlauthor{Maochao Xu}{isu}
		\icmlauthor{Peng Zhao}{jsnu}
	\end{icmlauthorlist}
	
	\icmlaffiliation{suibe}{School of Statistics and Data Science,
		Shanghai University of International Business and Economics,
		Shanghai, China}
	
	\icmlaffiliation{isu}{Department of Mathematics,
		Illinois State University, Normal, Illinois, USA}
	
	\icmlaffiliation{jsnu}{School of Mathematics and Statistics,
		Jiangsu Normal University, Xuzhou, China}
	
	\icmlcorrespondingauthor{Maochao Xu}{mxu2@ilstu.edu}
	
	\icmlkeywords{LLM routing, conformal risk control,
		factor copulas, cost-sensitive prediction}
	
	\vskip 0.3in
	]
	
	\printAffiliationsAndNotice{}
	
	\hypersetup{
		pdftitle={FactorRoute: Cost-Aware Conformal Routing of Large Language Models},
		pdfauthor={Yijia Li, Maochao Xu, Peng Zhao},
		pdfsubject={Research preprint}
	}

\begin{abstract}
Calling multiple large language models (LLMs) can improve coverage but increases inference cost. Existing risk-controlled routers do not fully capture query-specific joint failures, and coverage thresholding need not minimize expected cost. We propose \method{}, which combines marginal failure probabilities from an existing router with a one-factor copula representing residual query difficulty. With one dependence parameter per model, it estimates joint failure probabilities for arbitrary model subsets through one-dimensional integration. These estimates guide model ordering and a Lagrangian (LG) depth rule that trades cost against risk. Conformal calibration preserves the marginal risk guarantee regardless of estimation accuracy under exchangeability. We establish the oracle optimality of LG along prescribed model sequences and derive a finite-sample cost bound for the calibrated rule. Under augmented loss, \method{} reduces cost relative to \mbox{RACER-G} in every evaluated task/pool--target pair, often by about half. On \mbox{RouterBench}, its mean dollar cost is lower than that of independence in 14 of 15 task--target pairs and tied in the other at the reported precision, and lower than that of other dependence-aware routers' default policies in most.
\end{abstract}

\section{Introduction}\label{sec:intro}
Large language models (LLMs) are increasingly deployed in multi-model systems, in which models with different capabilities and inference costs can answer the same query \citep{chen2024,dekoninck2025,ong2025}. Calling multiple models can increase the probability that at least one answers correctly, but incurs additional cost. A router must therefore decide, for each query, which models to call and how many.

Risk-controlled routing formulates this trade-off as a constrained optimization problem. \mbox{RACER} \citep{hao2026} seeks to minimize the expected number of model calls subject to the probability that all selected models fail being at most a target $\alpha$. It constructs nested sets based on estimated model accuracies and calibrates them using conformal risk control \citep{angelopoulos2024}. However, selecting models based on their individual accuracies overlooks the dependence between their failures. Two highly accurate models may fail on the same queries \citep{kim2025}, so calling the second adds little coverage, whereas a less accurate model may answer correctly precisely when the first fails.

Existing dependence-aware routers address this issue only partially. \citet{mmt2026} use pairwise co-failure statistics to construct query-specific model orderings. Pairwise failure probabilities alone, however, do not determine the joint failure probability of larger sets. CopRoute \citep{kasa2026} constructs a common ordering from empirical co-failure patterns in a design sample but estimates joint failure probabilities for depth selection under the independence assumption. A remaining challenge is therefore to estimate the joint failure probability of an arbitrary subset of models for a given query without fitting a high-dimensional dependence model. A second limitation concerns how many models to call. Existing coverage-threshold rules select the smallest set whose estimated risk falls below a common threshold, without considering the cost of reducing risk. Under an average-risk constraint, however, achieving the same reduction in risk may be considerably cheaper for some queries than for others. Even when model costs are equal, coverage thresholding need not minimize the expected number of calls.

This raises the question:
\emph{How can a router estimate query-specific joint failure probabilities and use these estimates to reduce expected inference cost while preserving the risk guarantee?}

We propose \method{}, a cost-aware conformal router that addresses both challenges. It takes marginal failure probabilities from an existing router and uses a shared latent factor to represent residual query difficulty beyond what the router predicts. Each model is connected to this factor through a bivariate link copula. The resulting factor copula captures higher-order dependence with only one dependence parameter per model and expresses the joint failure probability of any model subset as a one-dimensional integral.

The estimated joint failure probabilities guide model ordering by quantifying the additional coverage provided by each model. Rather than imposing a common coverage threshold, \method{} introduces a Lagrangian (LG) depth rule that trades off the estimated cost and risk of each candidate set. This allows the router to allocate calls across queries according to the cost of reducing risk. The depth rule can also accommodate alternative model orderings selected on validation data. A single risk weight is then calibrated on a separate calibration sample, preserving the marginal risk guarantee under exchangeability without requiring the dependence model to be correctly specified.

Under augmented loss, \method{} reduces cost relative to \mbox{RACER-G} in every evaluated task/pool--target pair, often by about half. On \mbox{RouterBench}, where dollar costs are available, its mean cost is lower than that of independence in 14 of 15 task--target pairs and tied in the remaining pair at the reported precision, and lower than the default policies of other dependence-aware routers in most pairs. Controlled comparisons on \mbox{RouterBench} further demonstrate the separate benefits of modeling dependence and using the LG depth rule (Section~\ref{sec:experiments}).

Our contributions are summarized as follows:

i) We develop a parsimonious factor-copula approach to estimating query-specific joint failure probabilities for arbitrary subsets of models. It accommodates any router that provides marginal failure probabilities and captures higher-order dependence with only $m$ dependence parameters for $m$ models.

ii) We introduce a cost-aware LG depth rule derived from the risk-constrained routing problem. When costs and joint failure probabilities are known, the rule minimizes expected cost at each risk level it attains among policies restricted to the candidate sequences. We further characterize the weights at which different depths enter the selected set (Theorem~\ref{thm:entries}).

iii) We establish conditions under which estimation errors preserve
the oracle greedy order and induce bounded changes in LG depth
selection (Theorem~\ref{thm:error} and Proposition~\ref{prop:stability}).
We further establish a finite-sample cost bound for the calibrated
rule relative to its oracle counterpart, quantifying the effects
of estimation errors, ranking instability, and calibration
uncertainty (Theorem~\ref{thm:transport}).

\section{Background}\label{sec:setting}
Let $X\in\cX$ denote a random query, including all information available before invoking any candidate LLM, and let $\M=\{1,\ldots,m\}$ be the model pool. Under a fixed generation and grading protocol, $Y_j$ indicates whether model $j$ answers correctly and $D_j=1-Y_j$ indicates failure. The marginal and joint failure probabilities are
\begin{equation}\label{eq:q}
\begin{aligned}
 v_j(x)&=\Pp(D_j=1\mid X=x),\\
 q_x(S)&=\Pp(D_j=1\ \forall j\in S\mid X=x),
 \quad S\subseteq\M,
\end{aligned}
\end{equation}
with $q_x(\emptysetm)=1$. Write $p_j(x)=1-v_j(x)$ and $\bY=(Y_1,\ldots,Y_m)$. Calling model $j$ has conditional expected cost $c_j(x)>0$, so $b_x(S)=\sum_{j\in S}c_j(x)$. Unit costs recover the number of calls. We use an estimate $\widehat c_j(x)$ when the cost is not known before inference.

\paragraph{Problem Formulation.}
Following \mbox{RACER}, we consider a cost-free null action $\botm$ to cover queries for which all models fail, and write $\Mp=\M\cup\{\botm\}$. For $A\subseteq\Mp$, let $S(A)=A\cap\M$ and $z(A)=\ind\{\botm\in A\}$. The miss and augmented losses are
\begin{equation}\label{eq:null}
\begin{aligned}
 L_{\rm r}(A,\bY)&=\textstyle\prod_{j\in S(A)}D_j,\\
 L_{\rm a}(A,\bY)&=L_{\rm r}(A,\bY)-z(A)L_{\rm r}(\M,\bY).
\end{aligned}
\end{equation}
The miss loss is one when no selected model answers correctly. The augmented loss additionally credits the null when no model in the pool is correct. Their conditional risks are $q_x(S(A))$ and $q_x(S(A))-z(A)q_x(\M)$.

For a set-valued rule $\pi:\cX\to2^{\Mp}$, let $C(\pi)=\E[b_X(S(\pi(X)))]$ and $R(\pi)=\E[L(\pi(X),\bY)]$. Our objective generalizes the $\alpha$-valid optimal routing problem of \citet{hao2026}:
\begin{definition}[$\alpha$-Valid Optimal Routing with Costs]\label{def:vor}
For $\alpha\in(0,1)$ and $L\in\{L_{\rm r},L_{\rm a}\}$, seek
\begin{equation}\label{eq:ideal}
 \pi^\star\in\argmin_\pi C(\pi)
 \quad\text{subject to}\quad R(\pi)\leq\alpha.
\end{equation}
\end{definition}
Because the joint distribution is unknown, \method{} constructs nested candidate sets $\widehat A_u(x)$ indexed by a weight $u\in[0,1]$ and uses a separate calibration sample to choose one weight for all queries.

\section{\method}\label{sec:algorithm}
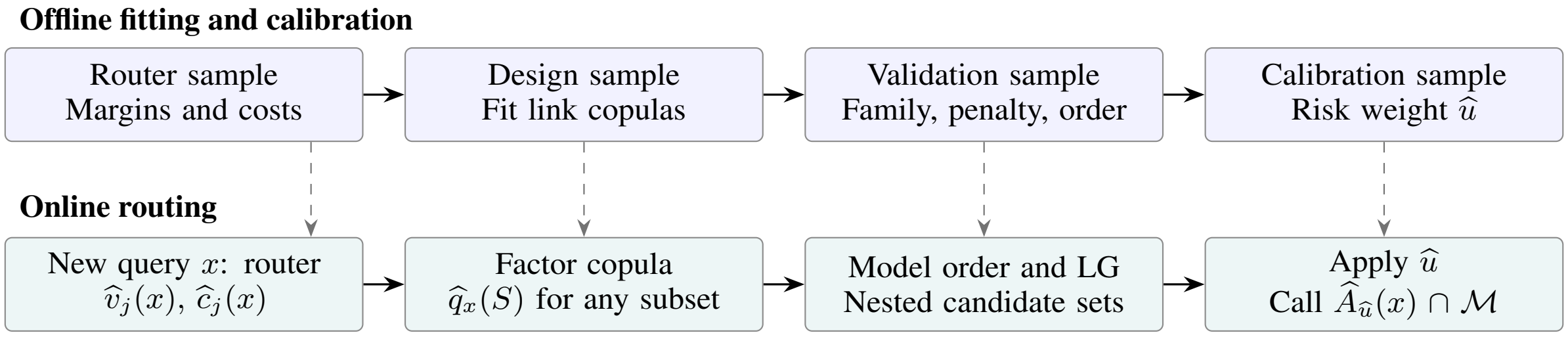
\begin{figure*}[t]
\centering
\begin{tikzpicture}[
  font=\small,
  nodebox/.style={draw=black!45,rounded corners=2pt,align=center,
    text width=3.42cm,minimum height=0.94cm,inner sep=2.6pt},
  offline/.style={nodebox,fill=blue!5},
  online/.style={nodebox,fill=teal!7},
  flow/.style={-{Stealth[length=2.1mm]},semithick},
  learned/.style={-{Stealth[length=1.8mm]},dashed,draw=black!55}
]
\node[font=\small\bfseries,anchor=west] at (-1.78,2.07) {Offline fitting and calibration};
\node[offline] (router) at (0,1.34) {Router sample\\Margins and costs};
\node[offline] (fit) at (4.03,1.34) {Design sample\\Fit link copulas};
\node[offline] (valid) at (8.06,1.34) {Validation sample\\Family, penalty, order};
\node[offline] (cal) at (12.09,1.34) {Calibration sample\\Risk weight $\widehat u$};
\draw[flow] (router)--(fit);
\draw[flow] (fit)--(valid);
\draw[flow] (valid)--(cal);
\node[font=\small\bfseries,anchor=west] at (-1.78,0.19) {Online routing};
\node[online] (query) at (0,-0.57) {New query $x$: router\\$\widehat v_j(x),\,\widehat c_j(x)$};
\node[online] (prob) at (4.03,-0.57) {Factor copula\\$\widehat q_x(S)$ for any subset};
\node[online] (order) at (8.06,-0.57) {Model order and LG\\Nested candidate sets};
\node[online] (calls) at (12.09,-0.57) {Apply $\widehat u$\\Call $\widehat A_{\widehat u}(x)\cap\M$};
\draw[flow] (query)--(prob);
\draw[flow] (prob)--(order);
\draw[flow] (order)--(calls);
\draw[learned] ([xshift=1.28cm]router.south)--([xshift=1.28cm]query.north);
\draw[learned] (fit.south)--(prob.north);
\draw[learned] (valid.south)--(order.north);
\draw[learned] (cal.south)--(calls.north);
\end{tikzpicture}
\caption{Overview of \method{}. The fitted router supplies query-specific failure margins and cost estimates. The design sample fits the dependence model; validation selects its link family, penalty and ordering procedure. A separate calibration sample fixes the risk weight. At deployment, the fitted probabilities and that weight determine which models to call.}
\label{fig:overview}
\end{figure*}

Figure~\ref{fig:overview} illustrates the procedure. We estimate joint failures, construct nested model sets using the LG rule, and calibrate the weight on labelled queries. Router, design, validation and calibration samples have distinct roles and are disjoint.

\subsection{Joint Failure via a Factor Copula}\label{sec:model}
\paragraph{Margins.}\label{sec:margins}
Any router that predicts failure probabilities can supply the margins. We use a $k$-nearest-neighbor router \citep{hu2024,hao2026,mmt2026}. If $f_j(x)$ is the number of failures of model $j$ among the $k$ closest router-sample queries in the embedding space, we estimate
\[
 \widehat v_j(x)=\frac{f_j(x)+1/2}{k+1}.
\]
The smoothing keeps the estimates in $(0,1)$.

\paragraph{Dependence.}\label{sec:factor}
We introduce a latent variable $W$ for residual difficulty beyond that captured by the router. Conditional on $X=x$, let $W$ and each $U_j$ have uniform margins on $(0,1)$, and represent failures by
\begin{equation}\label{eq:copula}
 D_j=\ind\{U_j\leq v_j(x)\},\quad
 \mathbf U\mid X=x\sim C_x.
\end{equation}
In the one-factor copula \citep{krupskii2013,nikoloulopoulos2015}, the pair $(U_j,W)$ is linked by a bivariate copula $C_j$, and $U_1,\ldots,U_m$ are conditionally independent given $(W,X)$. The links are shared across queries. Conditioning on $W$ gives
\begin{equation}\label{eq:gauss}
\begin{aligned}
 q_x(S)&=\int_0^1\prod_{j\in S}\pi_j(w;x)\,dw,\\
 \pi_j(w;x)&=C_{j\mid W}(v_j(x)\mid w),
\end{aligned}
\end{equation}
where $C_{j\mid W}(v\mid w)=\partial C_j(v,w)/\partial w$. The model preserves the specified margins since $\int_0^1\pi_j(w;x)\,dw=v_j(x)$. Binary data identify the copula only at the relevant thresholds; these values suffice for evaluating joint failure.

We consider Gaussian, Clayton and survival Gumbel links, with nonnegative dependence, for which $\pi_j(w;x)$ is nonincreasing in $w$: smaller $W$ means harder queries. Clayton and survival Gumbel links allow lower-tail dependence (formulas in Appendix~\ref{app:factor}; simulation in Appendix~\ref{app:tailsim}). Every family uses one parameter per model, compared with $m(m-1)/2$ for an unrestricted Gaussian correlation matrix or a full vine with one-parameter pair copulas \citep{joe2014} (50 versus 1,225 parameters at $m=50$). Moreover, a joint failure probability for any subset requires just a one-dimensional integral.

\paragraph{Estimation.}\label{sec:estimation}
Holding the fitted router fixed, we estimate link parameters $\theta=(\theta_1,\ldots,\theta_m)$ on a disjoint design sample of $n_d$ complete failure vectors. Let $\pi_{ij}(w)=C_{j\mid W}(\widehat v_j(x_i)\mid w;\theta_j)$.
We maximize the penalized marginal log-likelihood
\begin{equation}\label{eq:lik}
\begin{split}
\ell_\omega(\theta)={}&
\sum_{i=1}^{n_d}\log\int_0^1
\prod_{j=1}^m\pi_{ij}(w)^{D_{ij}}\{1-\pi_{ij}(w)\}^{1-D_{ij}}\,dw\\
&-\omega\sum_{j=1}^m\{\tau(\theta_j)-\bar\tau\}^2,
\end{split}
\end{equation}
where $\tau(\theta_j)$ is Kendall's $\tau$ of the link and $\bar\tau$ its mean across models. The penalty shrinks the link strengths toward a common value, as in regularized item response models \citep{mislevy1986}. The likelihood uses complete failure patterns, including those of three or more models.

We maximize~\eqref{eq:lik} by penalized EM \citep{bock1981,green1990}. The E-step evaluates the posterior of $W$ on a quadrature grid; holding $\bar\tau$ fixed separates the M-step into one-dimensional optimizations and gives monotone ascent for exact M-steps (Appendix~\ref{app:model-details}; numerical diagnostics in Table~\ref{tab:app-fit}). We select both the link family and penalty by unpenalized validation log-likelihood.

\subsection{Complementary Ordering and LG Depth}\label{sec:order}
Let $j_1(x)$ be the router's top-ranked model. We always call it so that its answer is available to the downstream selector. Starting from $P_1=\{j_1(x)\}$, we add the model with largest estimated incremental coverage:
\begin{equation}\label{eq:greedy}
 j_{k+1}\in\argmax_{j\notin P_k}\widehat\Delta_j(P_k),
 \quad P_{k+1}=P_k\cup\{j_{k+1}\},
\end{equation}
where $\widehat\Delta_j(S)=\qhat_x(S)-\qhat_x(S\cup\{j\})$. The corresponding true gain is
\begin{equation}\label{eq:gain}
 \Delta_j(S)=\Pp(Y_j=1,\ D_\ell=1\ \forall\ell\in S\mid X=x).
\end{equation}
The sequential coverage principle follows \citet{mmt2026}. Using the $K$ midpoint nodes $s_k$ and positive weights $\lambda_k$ of Appendix~\ref{app:numeval}, the estimated gain is
\[
 \widehat\Delta_j(S)=\sum_{k=1}^K\lambda_k\{1-\widehat\pi_j(s_k;x)\}\prod_{\ell\in S}\widehat\pi_\ell(s_k;x),
\]
which favors models that succeed in regions where the selected models tend to fail. Updating the stored products yields an $O(Km^2)$ ordering computation.

A single factor may not capture all model-specific complementarities. We also consider the order fitted by CopRoute \citep{kasa2026} to the design co-failures, with $j_1(x)$ moved to the front. We evaluate both orders using the same copula and depth rule, preliminarily calibrate each on validation data, and select the one with lower cost among issued rules (ties, or neither issued, go to the one-factor order).  We refer to this procedure as \method{} and to the variant that always uses the one-factor order as \methodF{}. Because \methodF{} computes both its order and its depth from $\qhat_x$, comparing it with independence isolates the contribution of the conditional joint failure model.

The chosen order induces a nested sequence $A_0(x)\subseteq\cdots\subseteq A_T(x)$, starting with $A_0(x)=\{j_1(x)\}$. Under augmented loss the null is inserted immediately after $j_1(x)$; otherwise it is absent. Write $S_t=A_t\cap\M$ and $z_t=\ind\{\botm\in A_t\}$. The estimated depth cost and risk are
\begin{equation}\label{eq:depthcostrisk}
\begin{aligned}
 \widehat b_t(x)&=\textstyle\sum_{j\in S_t}\widehat c_j(x),\\
 \widehat r_t(x)&=\qhat_x(S_t)-z_t\qhat_x(\M).
\end{aligned}
\end{equation}
The oracle quantities $b_t,r_t$ use the true costs and probabilities. The \emph{LG rule} selects
\begin{equation}\label{eq:allocation}
 \widehat t_u(x)=\max\argmin_{0\leq t\leq T}
 \{(1-u)\widehat b_t(x)+u\widehat r_t(x)\},
\end{equation}
and sets $\widehat A_u(x)=A_{\widehat t_u(x)}(x)$. For $u<1$, the criterion is equivalent to $\widehat b_t+\eta\widehat r_t$, where $\eta=u/(1-u)$. The same multiplier across queries reflects the average-risk constraint in~\eqref{eq:ideal}: extra calls are allocated where the reduction in risk justifies the cost. Depths with unfavorable trade-offs may be skipped. The coverage-threshold (CT) rule of \citet{mmt2026} instead selects the smallest depth with estimated risk strictly below $1-u$, or the full pool if none exists. It does not account for unequal costs in depth selection.

\subsection{Calibration}\label{sec:validity}
After freezing the router, copula and ordering procedure, we use a separate calibration sample of $n$ labelled queries. For query $i$, define the entry weight for zero loss,
\[
 H_i=\min\{u\in[0,1]:L(\widehat A_u(X_i),\bY_i)=0\},
\]
with $H_i=+\infty$ if no weight gives zero loss. The LG and CT families are nested and right-continuous and select the full pool at $u=1$ (Theorem~\ref{thm:entries}; Appendix~\ref{app:ct}), so loss one is equivalent to $H_i>u$.

The calibrated weight is
\begin{equation}\label{eq:rank}
 \widehat u=H_{(k_n)},\qquad
 k_n=n+1-\lfloor\alpha(n+1)\rfloor,
\end{equation}
where $H_{(n+1)}=+\infty$. When $k_n\leq n$ and the order statistic is finite, $\widehat u$ is the smallest weight satisfying
\[
 \frac{1+\sum_{i=1}^n\ind(H_i>u)}{n+1}\leq\alpha
\]
\citep{angelopoulos2024}. Under miss loss, a value $\widehat u=+\infty$ means that the rule is not issued. Under augmented loss, full-pool selection has zero loss; if $k_n=n+1$, set $\widehat u=1$.

Conditional on all components fixed before calibration, exchangeability of the calibration queries and a new query gives
\begin{equation}\label{eq:validity}
\begin{aligned}
 \E L_{\rm a}(\widehat A_{\widehat u}(X),\bY)&\leq\alpha,\\
 \E[I L_{\rm r}(\widehat A_{\widehat u}(X),\bY)]&\leq\alpha,
\end{aligned}
\end{equation}
where $I$ indicates issuance under miss loss and the product is zero when the rule is not issued \citep{angelopoulos2024,hao2026}. The argument is given in Appendix~\ref{app:calibration-proof}. These bounds average over the calibration sample and the new 
query. For the miss loss, the guarantee does not condition on 
whether calibration produces a routing rule.
 They control set loss rather 
than the correctness of the returned answer. The accuracy of 
$\qhat_x$ affects routing performance but not the validity of 
the risk guarantees.

\begin{algorithm}[htb!]
\caption{\method{}}\label{alg:main}
\begin{algorithmic}[1]
\REQUIRE Fitted router margins and cost estimates; design, validation and calibration samples; loss; $\alpha$.
\STATE Fit candidate link families and penalties by~\eqref{eq:lik}; select by validation likelihood.
\STATE Compare the two orders using preliminary validation calibration; freeze the selected procedure.
\FOR{each calibration query $(X_i,\bY_i)$}
  \STATE Construct the order with $j_1(X_i)$ first and insert the null for augmented loss.
  \STATE Compute depth costs and risks via~\eqref{eq:depthcostrisk}.
  \STATE Compute LG entry weights (Theorem~\ref{thm:entries}); record $H_i$.
\ENDFOR
\STATE Set $\widehat u$ by~\eqref{eq:rank} with its endpoint conventions.
\IF{miss-loss rule not issued}
  \STATE Return no rule.
\ELSE
  \STATE For new $x$, construct the order and call the models in $\widehat A_{\widehat u}(x)$.
\ENDIF
\end{algorithmic}
\end{algorithm}

\section{Theoretical Analysis}\label{sec:theory}
In this section, we establish the optimality of the LG rule and examine how estimation errors and finite-sample calibration affect routing decisions and expected cost. Proofs are in Appendix~\ref{app:proofs}.

\subsection{Optimality  of LG}\label{sec:lgrule}
Fix a query and a candidate sequence, with nondecreasing costs $b_t$ and nonincreasing risks $r_t$. For $d,z\geq0$, define $\psi(d,z)=d/(d+z)$ if $d>0$ and $\psi(0,z)=0$.

\begin{theorem} \label{thm:entries}
With true costs and risks, for every $u\in[0,1)$ the LG rule minimizes
\[
 \E[(1-u)b_{t(X)}(X)+ur_{t(X)}(X)]
\]
over all policies (including randomized ones) that select a depth along each prescribed sequence. Consequently, no such policy attains weakly smaller risk at strictly smaller expected cost. Moreover, for every $u\in[0,1]$, LG selects depth at least $t$ exactly when $u\geq e_t$, where $e_0=0$ and
\begin{equation}\label{eq:minmax}
 e_t=\min_{s\geq t}\max_{r<t}
 \psi(b_s-b_r,r_r-r_s),\quad t\geq1.
\end{equation}
The entry weights are nondecreasing in depth. Consequently, 
the selected sets are nested and right-continuous in $u$, 
with the full pool selected at $u=1$.
\end{theorem}
 
Theorem~\ref{thm:entries} shows that, with known costs and risks,
LG minimizes expected cost among policies restricted to the
candidate sequences at each risk level it attains for $u<1$.
By applying a common risk weight across queries, LG allocates
additional calls where risk can be reduced most cost-effectively.
The entry weight $e_t$ characterizes the smallest weight at which
the risk reduction justifies reaching depth $t$ or beyond.
This allows LG to skip depths with unfavorable cost--risk
trade-offs while preserving the nestedness required for calibration.

 \subsection{Stability under Estimation Error}
\label{sec:reorder}\label{sec:learn}

When costs and joint failure probabilities are estimated, 
estimation errors may affect both the ordering of models 
and the depth selected by the LG rule. We examine the 
stability of these two components in turn.

The estimation error in $\qhat_x(S)$ arises from three sources:
the estimation of the margins, the fitting of the copula, and
numerical integration. Let $a_j=|\widehat v_j(x)-v_j(x)|$,
$a=\max_j a_j$, $d$ be the largest copula error at the true
margins (including misspecification), and $\xi$ the largest
numerical integration error from the grid in Appendix~\ref{app:numeval}. Theorem~\ref{thm:error}(i) in 
Appendix~\ref{app:sec4} establishes that, for any $S\subseteq\M$,
\[
 |\qhat_x(S)-q_x(S)|
 \leq \sum_{j\in S}a_j+d+\xi
 \leq |S|a+d+\xi.
\]
For the augmented loss, if the estimation errors in $q_x(S)$
and $q_x(\M)$ are bounded by $\eps$, the corresponding risk
error is at most $2\eps$.

 The design-fitted order does not depend on $\qhat_x$, whereas
the greedy order may change with estimation errors.
Let $\Gamma(x)$ be the smallest gap between the two lowest
candidate joint failure probabilities across the steps of 
the oracle greedy order with at least two remaining candidates.
Theorem~\ref{thm:error}(ii) shows that if $\Gamma(x)>2\eps$
and the joint failure estimation errors are bounded by $\eps$
along the oracle order and its one-model extensions, then
the estimated and oracle orders coincide. 


 We next examine how estimation errors affect depth selection
when the candidate sequence remains unchanged. Write
$\widehat e_t$ for the estimated entry weights and $A^o_u$
for the oracle sets. For convenience, extend the oracle
family by setting $A^o_v(x)=A_0(x)$ for $v<0$ and
$A^o_v(x)=A_T(x)$ for $v>1$.

\begin{proposition}
\label{prop:stability}
Suppose the oracle and estimated costs and risks are monotone
along the same sequence, $|\widehat b_t-b_t|\leq\zeta$ and
$|\widehat r_t-r_t|\leq\eps_e$ for all $t$, zero cost
increments coincide, and all positive cost differences
are at least $c_{\min}>0$ in both systems. Then
\begin{equation}\label{eq:thresholdlip}
 |\widehat e_t-e_t|\leq\tau,\qquad
 \tau=\min\{1,2(\zeta+\eps_e)/c_{\min}\},
\end{equation}
and
\begin{equation}\label{eq:sandwich}
 A^o_{u-\tau}(x)\subseteq\widehat A_u(x)
 \subseteq A^o_{u+\tau}(x).
\end{equation}
\end{proposition}

Proposition~\ref{prop:stability} shows that estimation errors
lead to bounded shifts in the entry weights. Consequently,
the estimated selection lies between two oracle selections
at nearby risk weights (Appendix~\ref{app:sec4}). Together, the ranking and depth
stability results provide the basis for bounding the cost
of the calibrated rule in the next subsection.
\subsection{Cost After Calibration}\label{sec:transport}
To assess the effects of estimation and calibration, we compare the calibrated LG rule with its oracle counterpart. The oracle retains the first model, the position of the null, and the selected ordering procedure. It constructs the greedy order using the true joint failure probabilities $q_x$, or retains the design-fitted order, and selects the depth using the true costs and risks.

Let $B^o(u)=\E[b_X(A^o_u(X)\cap\M)]$ denote the oracle's expected cost at weight $u$, and assume $0\leq b_X(S)\leq B$. Let $H^o$ be the oracle analogue of the calibration score, with distribution function $F^o$ and quantile function
\[
Q^o(p)=\inf\{u\in[0,1]:F^o(u)\geq p\},
\]
where $\inf\emptyset=+\infty$. When finite, $u_*=Q^o(1-\alpha)$ is the smallest oracle weight satisfying the population risk constraint. All population quantities are conditional on the fitted components, while $C(\widehat A_{\widehat u})$ denotes the expected cost for a new query conditional also on the calibration sample.

\begin{assumption} \label{ass:path}
Conditional on the fitted components, calibration observations are iid from the new-query population. Outside a fixed set of queries of probability at most $\beta$,~\eqref{eq:sandwich} holds with a common $\tau$ for all $u$.
\end{assumption}

Under uniform joint failure and cost error bounds $\eps,\zeta$ and the conditions of Proposition~\ref{prop:stability},
Theorem~\ref{thm:error}(ii) and Proposition~\ref{prop:stability}
imply that we may take $\beta=\Pp\{\Gamma(X)\leq2\eps\}$
for the greedy order and $\beta=0$ for the design-fitted order,
with $\eps_e=\eps$ for the miss loss and $2\eps$ for the
augmented loss. To account for finite-sample calibration, let $\ell_n=n-k_n$
be the maximum number of calibration misses allowed.
Define
\begin{equation}\label{eq:pin}
 \pi_n(\delta)=\max\{\pi\in[0,1]:
 \Pp(\mathrm{Bin}(n,\pi)\leq\ell_n)\geq1-\delta\}.
\end{equation}
Thus, a fixed rule with loss probability at most
$\pi_n(\delta)$ satisfies the empirical calibration criterion
with probability at least $1-\delta$.
Set $p_+=1-\pi_n(\delta)+\beta$ and $v_+=Q^o(p_+)$.

\begin{theorem} \label{thm:transport}
Under Assumption~\ref{ass:path}, let $\alpha\geq1/(n+1)$, $\delta\in(0,1)$, $p_+\leq1$, and $v_+<\infty$ for miss loss. With probability at least $1-\delta$ over calibration, the rule is issued and
\begin{equation}\label{eq:transport}
 C(\widehat A_{\widehat u})
 \leq B^o(\min\{1,v_++2\tau\})+B\beta.
\end{equation}
\end{theorem}
Theorem~\ref{thm:transport} shows that, with high probability, 
the expected cost of the calibrated rule is bounded by that 
of the oracle at an adjusted risk weight, plus at most $B\beta$ 
for queries with unstable routing decisions. The weight $v_+$ 
accounts for finite-sample calibration and these exceptional 
queries, while the additional shift $2\tau$ accounts for 
estimation errors in both calibration and depth selection.

\section{Experiments}\label{sec:experiments}
We examine whether conditional dependence improves joint failure estimation and calibrated routing, whether the LG rule reduces dollar costs, and how cheaper sets affect downstream answer accuracy.
 
\subsection{Experimental Setup}
\paragraph{Benchmarks.}
We use recorded correctness and cost data. RouterEval \citep{huang2025} provides 541 instruction-following queries (\texttt{ifeval}; \citealp{zhou2023}); we draw pools of $m=10,20,50,100$ models with unit costs. \mbox{RouterBench} \citep{hu2024} records inference prices for 11 models. We study MMLU, ARC-Challenge, HellaSwag, Winogrande and MBPP. GSM8K was excluded after detecting that its common long preamble caused identical query embeddings (Appendix~\ref{app:experiments}).

\paragraph{Protocol.}
In each of 20 repetitions, we partition the queries into five nonoverlapping samples: the router sample (20\%) for estimating marginal failure probabilities and expected costs; the design sample (30\%) for fitting the factor copula and the design-based order; the validation sample (15\%) for selecting the link family, penalty weight, and ordering procedure; the calibration sample (20\%) for choosing the final risk weight; and the test sample (15\%) for evaluating realized risk and cost. All methods use the same partition within each repetition, allowing paired comparisons. The router uses $k=40$ neighbors, also predicting response costs from their mean recorded prices on \mbox{RouterBench}. Targets are $\alpha\in\{0.02,0.05,0.10\}$. The primary analysis used \methodF{} at $\alpha=0.05$ under augmented loss; the validation-selected \method{} and the 100-model pool were subsequent analyses (Appendix~\ref{app:experiments}). Wilcoxon signed-rank tests are paired by repetition and Holm-adjusted over tasks or pools within comparison; Appendix~\ref{app:experiments} details the protocol. Unless otherwise specified, \method{} and \methodF{} use the LG depth rule.

\paragraph{Baselines and Metrics.}
Independence uses $\qhat_x(S)=\prod_{j\in S}\widehat v_j(x)$, sharing \methodF{}'s margins, predicted costs and calibration protocol. We compare the released counting policy \citep{mmt2026}, default CopRoute (CopRoute-Ind; \citealp{kasa2026}), and \mbox{RACER-G} \citep{hao2026}; \mbox{RACER}'s paired comparisons are post hoc. We ablate the factor order, LG versus CT, linking families and permuted design labels. We report mean test loss, mean calls on RouterEval, and dollars per 1{,}000 queries on \mbox{RouterBench}. We also measure answer accuracy for the selected model with highest router-estimated accuracy. All experiments use released benchmark records. 

\begin{table*}[htb!]
\caption{Mean test cost under augmented loss at the primary target $\alpha=0.05$ (20 repetitions). FR denotes \method{} with the validation-selected order; FR-F uses the one-factor order; LG and CT denote depth rules.   Bold denotes the smallest reported mean in a row. Full cost and miss-loss issuance results are in Tables~\ref{tab:app-cost-aug} and~\ref{tab:app-cost-miss}; paired comparisons are in Appendix~\ref{app:results}.}
\label{tab:e1}
\centering\small
\setlength{\tabcolsep}{6pt}
\begin{tabular}{@{}lrrrrrrr@{}}
\toprule
& Indep. & FR & \multicolumn{2}{c}{FR-F} & Counting & CopRoute & \mbox{RACER-G}\\
\cmidrule(lr){4-5}
& LG & LG & LG & CT & & &\\
\midrule
\multicolumn{8}{@{}l}{\emph{\mbox{RouterBench}: dollars per 1{,}000 queries}}\\
MMLU & 2.57 & \textbf{1.60} & 1.63 & 1.79 & 2.95 & 2.02 & 4.16\\
ARC-C & 0.91 & 0.90 & \textbf{0.89} & 0.92 & 0.95 & 0.93 & 1.10\\
HellaSwag & 2.29 & \textbf{1.89} & 2.18 & 2.54 & 2.33 & 2.35 & 3.85\\
Winogrande & 1.04 & \textbf{0.57} & 0.81 & 0.85 & 0.58 & \textbf{0.57} & 1.26\\
MBPP & 13.90 & \textbf{11.98} & 13.44 & 14.97 & 15.32 & 13.74 & 21.37\\
\midrule
\multicolumn{8}{@{}l}{\emph{RouterEval \texttt{ifeval}: model calls per query}}\\
$m=10$ & 3.58 & 3.71 & 3.56 & \textbf{3.48} & 3.63 & 3.55 & 5.38\\
$m=20$ & 4.63 & 4.68 & 4.49 & \textbf{4.45} & 5.28 & 4.78 & 9.96\\
$m=50$ & 8.46 & 7.83 & 8.36 & 8.28 & 9.06 & \textbf{7.79} & 18.93\\
$m=100$ & 9.65 & 8.51 & 8.62 & 8.48 & \textbf{8.02} & 8.83 & 21.91\\
\bottomrule
\end{tabular}
\end{table*}

\subsection{Results}
\paragraph{Overall Routing Performance.}
Table~\ref{tab:e1} compares mean costs at $\alpha=0.05$. On \mbox{RouterBench}, \method{} has lower mean cost than the four baselines on every task, except for a tie with CopRoute on Winogrande at the reported precision. Compared with independence, \method{} reduces the cost per 1,000 queries from \$2.57 to \$1.60 on MMLU and from \$1.04 to \$0.57 on Winogrande. On RouterEval, its mean call counts are comparable to those of other dependence-aware routers. Relative to \mbox{RACER-G}, \method{} reduces calls by 31--61\% on RouterEval and dollar costs by 19--62\% on \mbox{RouterBench} (Table~\ref{tab:app-paired-racer}). At the same risk target, its mean augmented test losses range from $0.038$ to $0.055$, compared with $0.037$ to $0.060$ across the baselines. Across all three targets, only \method{}, independence and \mbox{RACER-G} on Winogrande at $\alpha=0.10$ have mean augmented losses more than two standard errors above the target. Miss-loss risks average only over issued repetitions, whereas~\eqref{eq:validity} is unconditional on issuance (Table~\ref{tab:app-risk}).

\begin{figure*}[htb!]
\centering
\includegraphics[width=\textwidth]{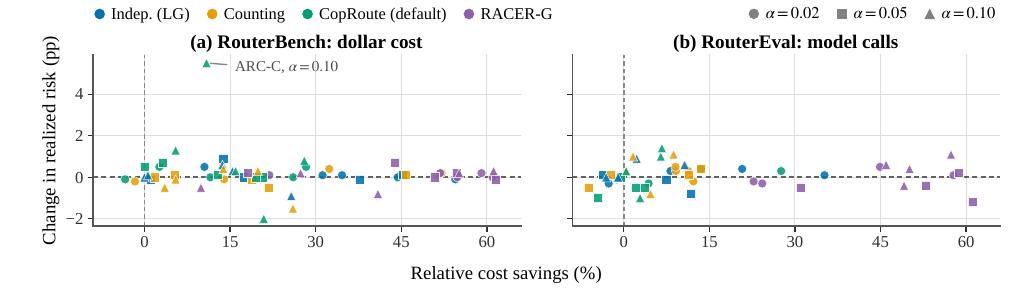}
\caption{\method{} versus four baselines (augmented loss). Each point is a task/pool--target pair, using reported means from Tables~\ref{tab:app-cost-aug} and~\ref{tab:app-risk}. Savings are relative to the baseline; risk changes are \method{} minus baseline (percentage points).}
\label{fig:overall-cost-risk}
\end{figure*}

Figure~\ref{fig:overall-cost-risk} compares the relative cost savings and differences in realized risk between \method{} and the four baselines at $\alpha\in\{0.02,0.05,0.10\}$ on both benchmarks. 
The cost advantage is particularly clear on \mbox{RouterBench}, where most comparisons with all four baselines yield positive savings. On RouterEval, substantial savings are observed relative to \mbox{RACER-G}, while the gains over other methods become more evident for larger model pools under stringent risk targets. For example, at $m=100$ and $\alpha=0.02$, \method{} requires 24.57 calls per query, compared with 37.91 for independence, 33.93 for CopRoute, and 58.22 for \mbox{RACER-G} (Table~\ref{tab:app-cost-aug}). In both panels, most realized-risk differences are concentrated around zero, indicating comparable risk levels across methods. At these matched risk targets, \method{} achieves lower mean cost in 94 of the 108 comparisons of reported means (Tables~\ref{tab:app-cost-aug} and~\ref{tab:app-risk}). 

At $\alpha=0.05$, \method{} and cost-weighted CopRoute (the released cost-weighted variant; post hoc, Appendix~\ref{app:price}) achieve comparable set coverage. Although cost-weighted CopRoute incurs lower inference costs, \method{} achieves higher returned-answer accuracy on all five \mbox{RouterBench} tasks, by 1.9--28.2 percentage points when returning the answer of the called model with the highest router score (Table~\ref{tab:app-answers}).

\paragraph{Effect of Order Selection.}
To assess the benefit of validation-based order selection, we compare \method{} with \methodF{}. At $\alpha=0.05$, order selection reduces mean cost on four of the five \mbox{RouterBench} tasks (Table~\ref{tab:e1}). The benefit is particularly apparent on Winogrande, where the design-fitted order is selected in 19 of 20 repetitions, reducing mean cost from \$0.81 to \$0.57 per 1,000 queries. Paired comparisons and residual-dependence diagnostics are in Table~\ref{tab:app-paired-h} and Appendix~\ref{app:results}.

\paragraph{Component Ablations.}
To isolate the contributions of dependence modeling and LG from the effect of validation-based order selection, we use \methodF{}. Table~\ref{tab:components} compares \methodF{} with independence under the same LG rule to assess dependence modeling, and with \methodF{} (CT) under the same ordering and joint failure estimates to assess cost-aware depth selection; the full paired comparisons are in Table~\ref{tab:app-paired}.

\begin{table}[htb!]
\caption{Component ablations on \mbox{RouterBench} at $\alpha=0.05$ under the augmented loss. Mean paired cost differences in dollars per 1,000 queries with 95\% $t$-intervals over 20 repetitions. Dependence: \methodF{} (LG) minus independence (LG). LG: \methodF{} (LG) minus \methodF{} (CT). Negative differences indicate cost savings. Realized risks (\%) are reported for independence (LG), \methodF{} (LG), and \methodF{} (CT), respectively. $^\ast$Holm-adjusted Wilcoxon $p<0.05$ over the five tasks.}
\label{tab:components}
\centering\scriptsize
\setlength{\tabcolsep}{2.5pt}
\begin{tabular}{@{}lccc@{}}
\toprule
Task & Dependence & LG & Realized risk\\
\midrule
MMLU & $-0.94$ [$-1.00$,$-0.88$]$^\ast$ & $-0.16$ [$-0.18$,$-0.15$]$^\ast$ & 5.0 / 4.9 / 4.9\\
ARC-C & $-0.02$ [$-0.04$,$0.00$]$^\ast$ & $-0.03$ [$-0.04$,$-0.02$]$^\ast$ & 4.7 / 4.6 / 4.4\\
HellaSwag & $-0.11$ [$-0.15$,$-0.08$]$^\ast$ & $-0.36$ [$-0.41$,$-0.31$]$^\ast$ & 5.0 / 5.2 / 5.1\\
Winogrande & $-0.23$ [$-0.38$,$-0.08$]$^\ast$ & $-0.04$ [$-0.06$,$-0.02$]$^\ast$ & 5.3 / 5.2 / 5.6\\
MBPP & $-0.46$ [$-1.69$,$0.76$] & $-1.53$ [$-2.44$,$-0.62$]$^\ast$ & 4.6 / 4.1 / 5.0\\
\bottomrule
\end{tabular}
\end{table}

Holding the depth rule fixed, replacing independence with the factor copula reduces mean cost on all five \mbox{RouterBench} tasks at $\alpha=0.05$, significantly on four, with comparable realized risks. Across all three risk targets, dependence modeling reduces cost in 14 of the 15 task--target pairs and ties in the remaining pair at the reported precision (Table~\ref{tab:app-cost-aug}). The permutation control further supports the contribution of learned dependence on MMLU and Winogrande, with more mixed results on the remaining tasks (Table~\ref{tab:app-perm}).

The benefits of dependence modeling also become more obvious when larger model sets are needed. On \texttt{ifeval}, at $m=100$ and $\alpha=0.02$, replacing independence with the factor copula reduces the average number of calls from 37.9 to 20.6 (46\% fewer). Permuting the design labels reduces the savings from 17.3 to 5.5 calls (Table~\ref{tab:app-perm}), providing further evidence of the value of learning dependence under stringent risk targets.
The validation diagnostics also show improved joint failure estimates. On \mbox{RouterBench}, the factor copula reduces validation 
negative log-likelihood by 7--25\% relative to independence. 
It also improves triple-failure estimation on all five tasks, 
although the improvement on Winogrande is modest. In particular, 
the mean absolute deviation decreases from $0.078$ to $0.019$ 
on MMLU and from $0.146$ to $0.051$ on MBPP 
(Tables~\ref{tab:app-families} and~\ref{tab:app-gof}; 
Figure~\ref{fig:calib}).

Holding the ordering and joint failure estimates fixed, LG significantly reduces cost relative to CT on all five \mbox{RouterBench} tasks at $\alpha=0.05$, with savings ranging from \$0.03 to \$1.53 per 1,000 queries. Across all three targets, LG reduces cost in all 15 task--target pairs (Table~\ref{tab:app-cost-aug}). At $\alpha=0.05$, price-aware ordering reduces mean LG cost on four tasks and ties on ARC-C at the reported precision; along this order, LG costs less than CT on all five (Table~\ref{tab:app-cost-ablation}). Figure~\ref{fig:cost-risk-components} gives the full cost--risk comparisons. With unit costs on \texttt{ifeval}, the two rules 
differ by at most 0.2 calls: LG is cheaper in all pools at 
$\alpha=0.02$, whereas CT is cheaper at $\alpha=0.05$ 
(significantly only for $m=10$ at that target; 
Tables~\ref{tab:app-cost-aug} and~\ref{tab:app-paired}). 
These results highlight the practical value of LG when 
models have heterogeneous inference costs.

\section{Related Work}\label{sec:related}

Routers and cascades allocate inference using quality and cost scores \citep{chen2024,ding2024,dekoninck2025,ong2025}. Conformal methods have been used to construct sets of generated responses \citep{quach2024} and control factuality \citep{mohri2024}. \mbox{RACER} \citep{hao2026} calibrates routed model sets via conformal risk control \citep{angelopoulos2024}. Cost-aware calibrated rules also appear in two-model cascades \citep{kotte2026} and device--edge routing \citep{xue2026}. Our LG rule addresses the average-risk constraint for nested sets of many models.

\citet{mmt2026} estimate query-specific sequential coverage from pairwise co-failures; CopRoute \citep{kasa2026} fits a fixed order and uses independence risks for stopping. Factor copulas \citep{krupskii2013,nikoloulopoulos2015} generalize Gaussian latent-factor models to heterogeneous, potentially tail-dependent links. Item response theory has been used to evaluate LLMs efficiently \citep{maiapolo2024}, and low-dimensional capability factors have been used to predict scaling behavior \citep{ruan2024}. In contrast, our factor represents residual query difficulty conditional on router margins, providing arbitrary-subset risk estimates for cost-aware routing.

 \section{Conclusion}\label{sec:discussion}
We introduced \method{}, a  conformal router that
determines which models to call and how many. The one-factor copula provides a parsimonious and computationally
efficient approach to estimating query-specific joint failure
probabilities for arbitrary model subsets. The LG depth rule balances risk reduction against inference cost
using a single weight shared across queries. We establish its oracle
optimality along prescribed model sequences,   and derive a finite-sample bound on
the cost of the calibrated rule relative to its oracle counterpart.
Under exchangeability, conformal calibration preserves marginal
risk control even if the copula is misspecified. Under the augmented
loss, \method{} achieves lower mean cost than \mbox{RACER-G} in every
evaluated setting and than independence in 14 of the 15
\mbox{RouterBench} task--target pairs, with comparable realized risks.
The benefits are particularly evident when inference costs vary
across models or stringent risk targets require larger model sets. Incorporating richer dependence structures
and extending risk control from the selected model set to the
returned answer are natural directions for future research.
\label{end:main}
\clearpage
\section*{Impact Statement}
This work contributes to the development of reliable and 
resource-efficient AI systems by enabling the coordinated use 
of multiple language models under statistical risk guarantees. 
Reducing unnecessary model calls can lower inference costs 
and computational resource consumption, potentially making 
reliable AI services more accessible. Beyond LLM routing, 
the proposed framework may inform the design of ensemble 
learning systems and other applications where multiple 
predictors exhibit dependent errors and decisions must balance 
cost and reliability.  

\section*{AI Disclosure Statement}
Generative AI tools were used in developing the manuscript and research. Claude was used to assist with coding,  and implementing and running the experimental pipeline and producing result tables.  The authors take responsibility for the scientific content, code, results and citations.

\IfFileExists{sections/references.tex}{\input{sections/references}}{%
  \ifreviewdraft
    \IfFileExists{icml2027.bst}{\bibliographystyle{icml2027}}{\bibliographystyle{icml2026}}
    \bibliography{references_draft}
  \fi
}
\clearpage
\appendix
\onecolumn
\section{Proofs}\label{app:proofs}

\subsection{Marginal Risk Control}\label{app:calibration-proof}

\begin{proof}[Proof of~\eqref{eq:validity}]
Condition on all components fixed before calibration, including
the fitted router, dependence model and ordering procedure.
For either loss function, define
\[
 H_i=\min\{u\in[0,1]:
 L(\widehat A_u(X_i),\bY_i)=0\},
 \qquad i=1,\ldots,n+1,
\]
with $H_i=+\infty$ if no such weight exists. Here
$(X_{n+1},\bY_{n+1})$ denotes the new query and its
correctness vector.

Since the selected sets are nested and right-continuous
in $u$, the loss is nonincreasing in $u$ and
\[
 L(\widehat A_u(X_i),\bY_i)
 =\ind\{H_i>u\},\qquad u\in[0,1].
\]
Moreover, each score $H_i$ is obtained by applying the same
fixed procedure to $(X_i,\bY_i)$. Thus, exchangeability of
the calibration queries and the new query implies
exchangeability of $H_1,\ldots,H_{n+1}$.

 First suppose that $k_n\leq n$. Let $R_{n+1}$ denote the
rank of $H_{n+1}$ among the $n+1$ scores, with ties broken
uniformly at random. By exchangeability,
\[
 \Pp(R_{n+1}=r)=\frac{1}{n+1},
 \qquad r=1,\ldots,n+1.
\]
The tie-breaking is used only for the proof and does not
alter the calibration procedure.

Recall that $H_{(k_n)}$ is the $k_n$th order statistic
of the $n$ calibration scores. If
$H_{n+1}>H_{(k_n)}$, then at least $k_n$ calibration
scores are strictly smaller than $H_{n+1}$. Consequently,
\[
 \{H_{n+1}>H_{(k_n)}\}
 \subseteq\{R_{n+1}>k_n\}.
\]
It follows that
\[
\begin{aligned}
 \Pp\{H_{n+1}>H_{(k_n)}\}
 &\leq \Pp(R_{n+1}>k_n)\\
 &=\frac{n+1-k_n}{n+1}\\
 &=\frac{\lfloor\alpha(n+1)\rfloor}{n+1}
 \leq\alpha,
\end{aligned}
\]
where the last equality follows from the definition
of $k_n$ in~\eqref{eq:rank}.

 Under the augmented loss, the full pool including the
null action has zero loss for every query. Therefore,
$H_i\leq1$ for all $i$. When $k_n\leq n$, the calibrated
weight $\widehat u=H_{(k_n)}$ is finite, and hence
\[
\begin{aligned}
 \E L_{\rm a}(\widehat A_{\widehat u}(X_{n+1}),
              \bY_{n+1})=\Pp(H_{n+1}>\widehat u)\leq\alpha.
\end{aligned}
\]
When $k_n=n+1$, we set $\widehat u=1$, which selects
the full pool including the null action. The augmented
loss is then identically zero, so the bound continues
to hold.

 Under the miss loss, a query may have score
$H_i=+\infty$ if every model fails. For $k_n\leq n$,
let
\[
 I=\ind\{H_{(k_n)}<+\infty\}
\]
indicate whether the calibrated routing rule is issued.
On the event $I=1$, the calibrated weight is finite
and the miss loss satisfies
\[
 L_{\rm r}(\widehat A_{\widehat u}(X_{n+1}),
            \bY_{n+1})
 =\ind\{H_{n+1}>H_{(k_n)}\}.
\]
On the event $I=0$, the product of $I$ and the miss loss
is defined to be zero. Therefore,
\[
\begin{aligned}
 \E\bigl[I L_{\rm r}(\widehat A_{\widehat u}(X_{n+1}),
                     \bY_{n+1})\bigr]
 &=\Pp\{I=1,\ H_{n+1}>H_{(k_n)}\}\\
 &\leq\Pp\{H_{n+1}>H_{(k_n)}\}\\
 &\leq\alpha.
\end{aligned}
\]
When $k_n=n+1$, the miss-loss rule is not issued, so
$I=0$ and the bound holds trivially.

Both bounds hold conditional on the components fixed
before calibration. Averaging over these components
establishes~\eqref{eq:validity}.
\end{proof}

\subsection{Optimality and Entry Weights}\label{app:sec5}
 \begin{proof}[Proof of Theorem~\ref{thm:entries}]
 
For a fixed query $x$ and weight $u\in[0,1]$, define
\[
 J_t(u;x)=(1-u)b_t(x)+ur_t(x).
\]
By definition, the LG rule selects
\[
 t_{\rm LG}(x)=\max\argmin_{0\leq t\leq T}J_t(u;x).
\]
Consider any competing policy $\pi$ that selects a depth
$t_\pi(x)$ along the same candidate sequence. Since
$t_{\rm LG}(x)$ minimizes $J_t(u;x)$, we have
\[
 (1-u)b_{t_{\rm LG}(x)}(x)+ur_{t_{\rm LG}(x)}(x)
 \leq
 (1-u)b_{t_\pi(x)}(x)+ur_{t_\pi(x)}(x).
\]
This inequality also holds for a randomized policy, since it
holds for every possible realization of the selected depth.
Taking expectations over the query and any randomization yields
\[
 \E\bigl[(1-u)b_{t_{\rm LG}(X)}(X)
          +ur_{t_{\rm LG}(X)}(X)\bigr]
 \leq
 \E\bigl[(1-u)b_{t_\pi(X)}(X)
          +ur_{t_\pi(X)}(X)\bigr],
\]
establishing the first claim.

Now suppose that the competing policy has expected risk no
greater than that of the LG rule, i.e.,
\[
 \E[r_{t_\pi(X)}(X)]
 \leq \E[r_{t_{\rm LG}(X)}(X)].
\]
Rearranging the preceding inequality gives
\[
\begin{aligned}
 &(1-u)\left\{
 \E[b_{t_{\rm LG}(X)}(X)]-
 \E[b_{t_\pi(X)}(X)]
 \right\}\\
 &\qquad\leq
 u\left\{
 \E[r_{t_\pi(X)}(X)]-
 \E[r_{t_{\rm LG}(X)}(X)]
 \right\}
 \leq 0.
\end{aligned}
\]
Since $u<1$, it follows that
\[
 \E[b_{t_{\rm LG}(X)}(X)]
 \leq \E[b_{t_\pi(X)}(X)].
\]
Thus, among policies restricted to the prescribed candidate
sequences, the LG rule minimizes expected cost at each risk
level it attains.

 Fix a query $x$ and suppress its dependence in the notation.
For any $t\geq1$, partition the candidate depths into two
groups: the shallower depths $r<t$ and the deeper depths
$s\geq t$. Since ties are broken in favor of the larger depth,
\[
 t_{\rm LG}\geq t
 \quad\Longleftrightarrow\quad
 \min_{s\geq t}J_s(u)\leq\min_{r<t}J_r(u).
\]
Equivalently, there exists a depth $s\geq t$ such that
\[
 J_s(u)\leq J_r(u)
 \qquad\text{for every }r<t.
\]
For any such pair $(r,s)$, we have
\[
\begin{aligned}
 J_s(u)-J_r(u)
 &=(1-u)(b_s-b_r)+u(r_s-r_r)\\
 &=(1-u)(b_s-b_r)-u(r_r-r_s).
\end{aligned}
\]
Let $d=b_s-b_r$ and $z=r_r-r_s$. By the monotonicity
of costs and risks along the sequence, $d,z\geq0$.
The condition $J_s(u)\leq J_r(u)$ is therefore equivalent to
\[
 d\leq u(d+z).
\]
If $d>0$, this inequality holds if and only if
\[
 u\geq \frac{d}{d+z}=\psi(d,z).
\]
If $d=0$, the inequality holds for every $u\in[0,1]$,
including the case $z=0$, consistent with the convention
$\psi(0,z)=0$.

Consequently, for a fixed depth $s\geq t$, its criterion
is no larger than that of every shallower depth $r<t$
if and only if
\[
 u\geq\max_{r<t}\psi(b_s-b_r,r_r-r_s).
\]
Since it suffices that at least one depth $s\geq t$
satisfies this condition, we obtain
\[
\begin{aligned}
 t_{\rm LG}\geq t
 &\quad\Longleftrightarrow\quad
 u\geq\min_{s\geq t}\max_{r<t}
       \psi(b_s-b_r,r_r-r_s)\\
 &\quad\Longleftrightarrow\quad u\geq e_t,
\end{aligned}
\]
which establishes~\eqref{eq:minmax}.

 We next show that the entry weights are nondecreasing
in depth. For $1\leq t<t'\leq T$, we have
\[
\begin{aligned}
 e_{t'}
 &=\min_{s\geq t'}\max_{r<t'}
   \psi(b_s-b_r,r_r-r_s)\\
 &\geq\min_{s\geq t'}\max_{r<t}
   \psi(b_s-b_r,r_r-r_s)\\
 &\geq\min_{s\geq t}\max_{r<t}
   \psi(b_s-b_r,r_r-r_s)
 =e_t.
\end{aligned}
\]
The first inequality follows because the maximum is taken
over a larger set of shallower depths, and the second
because the minimum is taken over a smaller set of deeper
depths.

Since $e_0=0$, the characterization of the entry weights
implies that
\[
 t_{\rm LG}(u)
 =\max\{t:e_t\leq u\}
 =\sum_{t=1}^T\ind\{e_t\leq u\}.
\]
Each indicator is nondecreasing and right-continuous in $u$.
Hence the selected depth has both properties. Moreover,
since $\psi(d,z)\in[0,1]$, all entry weights satisfy
$e_t\leq1$, implying that $t_{\rm LG}(1)=T$.

Finally, because the candidate sets are nested in depth,
for any $0\leq u\leq u'\leq1$,
\[
 A_{t_{\rm LG}(u)}(x)
 \subseteq A_{t_{\rm LG}(u')}(x).
\]
The selected sets are therefore nested and right-continuous
in the risk weight, and the corresponding query-level loss
is nonincreasing in $u$.
\end{proof}
\paragraph{Nestedness of CT.}\label{app:ct}
For the CT rule, depth $t\geq1$ is reached if and only if
$u\geq1-r_{t-1}$. Since the risks are nonincreasing in depth,
the entry weights are nondecreasing. Thus, the selected sets
are nested and right-continuous in $u$, with the full pool
selected at $u=1$. The same holds for estimated monotone risks.
 \subsection{Error Decomposition and Ranking Stability}
\label{app:sec4}

We first examine the three sources of error in estimating
joint failure probabilities and then establish conditions
under which these errors leave the greedy ordering unchanged.

Let $\widehat C_{S,x}$ denote the marginal copula of the
fitted model. Define
\[
\begin{aligned}
 a_j(x)&=|\widehat v_j(x)-v_j(x)|,\quad
 a(x)=\max_{j\in\M}a_j(x),\\
 d(x)&=\max_{S\subseteq\M}
 \left|\widehat C_{S,x}(v_S(x))-q_x(S)\right|,\\
 \xi(x)&=\max_{S\subseteq\M}
 \left|\qhat_x(S)-\widehat C_{S,x}(\widehat v_S(x))\right|.
\end{aligned}
\]
Here, $a_j(x)$ measures the margin estimation error,
$d(x)$ the copula estimation error, including model
misspecification, and $\xi(x)$ the numerical integration error.

Let $P_k^o(x)$ denote the set of the first $k$ models
in the oracle greedy order, with $P_1^o(x)=\{j_1(x)\}$.
Define $\Gamma(x)$ as the smallest gap between the two
lowest candidate joint failure probabilities across
the steps of the oracle greedy order with at least two
remaining candidates. Set $\Gamma(x)=+\infty$ if there
is no such step. Furthermore, let
\[
\begin{aligned}
 \mathcal N(x)
 ={}&\{P_1^o(x)\}\cup\bigcup_{k=1}^{m-1}
 \bigl\{P_k^o(x)\cup\{j\}:j\notin P_k^o(x)\bigr\}.
\end{aligned}
\]
Thus, $\mathcal N(x)$ contains the oracle prefixes and
all their one-model extensions.

\begin{theorem}[Error Decomposition and Ranking Stability]
\label{thm:error}
Fix $x$ and suppress it in the notation.
\begin{enumerate}[label=(\roman*),leftmargin=*]

\item For every $S\subseteq\M$,
\begin{equation}\label{eq:epsdecomp}
 |\qhat(S)-q(S)|
 \leq\sum_{j\in S}a_j+d+\xi
 \leq |S|a+d+\xi.
\end{equation}
If the estimation errors in the joint failure
probabilities of $S$ and $\M$ are at most $\eps$,
the corresponding augmented-risk error is at most
$2\eps$.

\item Suppose that
\[
 |\qhat(S)-q(S)|\leq\eps,
 \qquad S\in\mathcal N(x),
\]
and that $\Gamma(x)>2\eps$. Then the estimated and
oracle greedy orders coincide. Moreover,
\[
 |\mathcal N(x)|\leq 1+\frac{m(m-1)}{2}.
\]

\end{enumerate}
\end{theorem}

\begin{proof}[Proof of Theorem~\ref{thm:error}(i)]
We first recall a Lipschitz property of copulas.
Let $C_S$ be a copula on $[0,1]^{|S|}$, and consider
two vectors $u_S$ and $w_S$ that differ only in
coordinate $j$, with $u_j\leq w_j$. Since the
marginal distribution of $U_j$ is uniform,
\[
\begin{aligned}
 0
 &\leq C_S(w_S)-C_S(u_S)\\
 &=\Pp\bigl(u_j<U_j\leq w_j,\,
           U_\ell\leq u_\ell\ \forall\ell\neq j\bigr)\\
 &\leq\Pp(u_j<U_j\leq w_j)
 =w_j-u_j.
\end{aligned}
\]
Changing the coordinates successively and applying
the triangle inequality therefore gives
\[
 |C_S(u_S)-C_S(w_S)|
 \leq\sum_{j\in S}|u_j-w_j|.
\]

We now decompose the joint failure estimation error as
\[
\begin{aligned}
 \qhat(S)-q(S)
 ={}&
 \underbrace{\qhat(S)-\widehat C_S(\widehat v_S)}
 _{\text{Numerical error}}
 +\underbrace{\widehat C_S(\widehat v_S)
              -\widehat C_S(v_S)}
 _{\text{Margin error}}
 +\underbrace{\widehat C_S(v_S)-q(S)}
 _{\text{Copula error}}.
\end{aligned}
\]
By the definitions of $\xi$ and $d$, the absolute
values of the first and third terms are bounded by
$\xi$ and $d$, respectively. Applying the Lipschitz
property to the second term yields
\[
 \left|\widehat C_S(\widehat v_S)
       -\widehat C_S(v_S)\right|
 \leq\sum_{j\in S}|\widehat v_j-v_j|
 =\sum_{j\in S}a_j.
\]
Combining these three bounds gives
\[
 |\qhat(S)-q(S)|
 \leq\sum_{j\in S}a_j+d+\xi
 \leq |S|a+d+\xi,
\]
which establishes~\eqref{eq:epsdecomp}.

For the augmented loss, recall from~\eqref{eq:depthcostrisk}
that
\[
 r_t=q(S_t)-z_tq(\M),\qquad
 \widehat r_t=\qhat(S_t)-z_t\qhat(\M).
\]
Consequently,
\[
\begin{aligned}
 |\widehat r_t-r_t|
 &\leq|\qhat(S_t)-q(S_t)|
       +z_t|\qhat(\M)-q(\M)|\\
 &\leq(1+z_t)\eps
 \leq2\eps.
\end{aligned}
\]
This completes the proof.
\end{proof}

\begin{proof}[Proof of Theorem~\ref{thm:error}(ii)]
We establish ranking stability by induction. Both the
estimated and oracle greedy orders start with the same
model $j_1(x)$, so their first prefixes coincide.

Suppose that the two orders coincide through depth $k$,
and let
\[
 S=\widehat P_k=P_k^o
\]
be their common prefix. Write $j^o$ and $\widehat\jmath$
for the models selected next by the oracle and estimated
greedy rules, respectively. By definition,
\[
\begin{aligned}
 j^o&\in\argmin_{j\notin S}q(S\cup\{j\}), \quad 
 \widehat\jmath \in
 \argmin_{j\notin S}\qhat(S\cup\{j\}).
\end{aligned}
\]
Since $S$ is an oracle prefix, every candidate extension
$S\cup\{j\}$ belongs to $\mathcal N(x)$. The assumed
uniform error bound therefore applies to all candidates
at this step.

Suppose, for contradiction, that $\widehat\jmath\neq j^o$.
Then
\[
\begin{aligned}
 q(S\cup\{\widehat\jmath\})
 &\leq\qhat(S\cup\{\widehat\jmath\})+\eps\\
 &\leq\qhat(S\cup\{j^o\})+\eps\\
 &\leq q(S\cup\{j^o\})+2\eps.
\end{aligned}
\]
The first and third inequalities follow from the
estimation error bound, while the second follows from
the definition of the estimated greedy rule.

However, since $j^o$ is the oracle choice and
$\widehat\jmath\neq j^o$, the definition of $\Gamma(x)$
implies
\[
 q(S\cup\{\widehat\jmath\})
 -q(S\cup\{j^o\})
 \geq\Gamma(x)>2\eps,
\]
a contradiction. Thus, $\widehat\jmath=j^o$, and the
two orders also coincide through depth $k+1$.
By induction, the estimated and oracle greedy orders
coincide at every depth.

Finally, we bound the number of subsets on which
estimation error control is required. The initial
singleton contributes one set. At depth $k$, the
oracle prefix has $k$ models and admits $m-k$ candidate
extensions. Since each subsequent oracle prefix is
already included among these extensions,
\[
 |\mathcal N(x)|
 \leq 1+\sum_{k=1}^{m-1}(m-k)
 =1+\frac{m(m-1)}{2}.
\]
This completes the proof.
\end{proof}

\begin{proof}[Proof of Proposition~\ref{prop:stability}]
For any pair of depths $r<s$, let
\[
 d=b_s-b_r,\qquad z=r_r-r_s,
\]
and define their estimated counterparts by
\[
 \widehat d=\widehat b_s-\widehat b_r,\qquad
 \widehat z=\widehat r_r-\widehat r_s.
\]
By the monotonicity of costs and risks, these quantities
are nonnegative. Moreover, the assumed error bounds give
\[
 |\widehat d-d|\leq 2\zeta,\qquad
 |\widehat z-z|\leq 2\eps_e.
\]

If $d=0$, then $\widehat d=0$ by assumption, so that
$\psi(d,z)=\psi(\widehat d,\widehat z)=0$.
Otherwise, $d,\widehat d\geq c_{\min}$. By the triangle
inequality,
\[
\begin{aligned}
 &\left|\frac{d}{d+z}
       -\frac{\widehat d}{\widehat d+\widehat z}\right|\\
 &\quad\leq
 \left|\frac{d}{d+z}-\frac{\widehat d}{\widehat d+z}\right|
 +\left|\frac{\widehat d}{\widehat d+z}
       -\frac{\widehat d}{\widehat d+\widehat z}\right|\\
 &\quad=
 \frac{z|d-\widehat d|}{(d+z)(\widehat d+z)}
 +\frac{\widehat d|z-\widehat z|}
 {(\widehat d+z)(\widehat d+\widehat z)}\\
 &\quad\leq
 \frac{|d-\widehat d|+|z-\widehat z|}{c_{\min}}\\
 &\quad\leq\frac{2(\zeta+\eps_e)}{c_{\min}}.
\end{aligned}
\]
Since $\psi$ takes values in $[0,1]$, it follows that
\[
 |\psi(\widehat d,\widehat z)-\psi(d,z)|\leq\tau,
 \qquad
 \tau=\min\left\{1,\frac{2(\zeta+\eps_e)}{c_{\min}}\right\}.
\]

Recall from~\eqref{eq:minmax} that the oracle and estimated
entry weights are
\[
\begin{aligned}
 e_t&=\min_{s\geq t}\max_{r<t}
       \psi(b_s-b_r,r_r-r_s),\\
 \widehat e_t&=\min_{s\geq t}\max_{r<t}
       \psi(\widehat b_s-\widehat b_r,
            \widehat r_r-\widehat r_s).
\end{aligned}
\]
Because the preceding bound holds uniformly over all pairs
$(r,s)$, taking a maximum over $r$ preserves the bound.
Taking a minimum over $s$ also preserves it. Consequently,
\[
 e_t-\tau\leq\widehat e_t\leq e_t+\tau
\]
for every depth $t$, establishing~\eqref{eq:thresholdlip}.

To establish the set inclusions, recall that the oracle
rule selects a depth of at least $t$ at weight $u$ if and
only if $e_t\leq u$, and similarly for the estimated rule.
If $e_t\leq u-\tau$, then
\[
 \widehat e_t\leq e_t+\tau\leq u.
\]
Conversely, if $\widehat e_t\leq u$, then
\[
 e_t\leq\widehat e_t+\tau\leq u+\tau.
\]
It follows that
\[
 A^o_{u-\tau}(x)\subseteq\widehat A_u(x)
 \subseteq A^o_{u+\tau}(x).
\]
When either shifted weight lies outside $[0,1]$, the
corresponding inclusion follows from the endpoint
conventions for the oracle sets. This
establishes~\eqref{eq:sandwich}.
\end{proof}
\subsection{Calibrated Cost Bound}\label{app:transport-proof}

 \begin{proof}[Proof of Theorem~\ref{thm:transport}]
Throughout the proof, we condition on the components fixed
before calibration. Let $\mathcal E$ be the exceptional set
in Assumption~\ref{ass:path}, with
$\Pp(X\in\mathcal E)\leq\beta$.
Let $\widehat H$ and $H^o$ denote the zero-loss entry weights
for a new query under the estimated and oracle rules,
respectively, with distribution functions $\widehat F$
and $F^o$.

For any $v\in[0,1]$, the lower inclusion
in~\eqref{eq:sandwich} implies that, for $X\notin\mathcal E$,
\[
 A^o_v(X)\subseteq
 \widehat A_{\min\{1,v+\tau\}}(X).
\]
When $v+\tau\leq1$, this follows directly from the inclusion.
When $v+\tau>1$, it follows because $\widehat A_1(X)$
contains the full pool.

Since both loss functions are nonincreasing under set
inclusion, zero loss under the oracle rule at weight $v$
implies zero loss under the estimated rule at weight
$\min\{1,v+\tau\}$. Consequently,
\[
 \{H^o\leq v,\ X\notin\mathcal E\}
 \subseteq
 \{\widehat H\leq\min\{1,v+\tau\}\}.
\]
Taking probabilities gives
\begin{align}
 \widehat F(\min\{1,v+\tau\})
 &\geq \Pp(H^o\leq v,\ X\notin\mathcal E)
 \notag\\
 &\geq F^o(v)-\Pp(X\in\mathcal E)
 \notag\\
 &\geq F^o(v)-\beta.
 \label{eq:cdftransport}
\end{align}
Thus, increasing the oracle weight by $\tau$ compensates
for estimation errors outside the exceptional set, while
the exceptional set contributes at most $\beta$ to the
difference between the score distributions.
 
Recall that
\[
 p_+=1-\pi_n(\delta)+\beta,
 \qquad v_+=Q^o(p_+).
\]
By the feasibility conditions of the theorem, $v_+$ is
finite. The definition of the quantile and the right-continuity
of $F^o$ imply that
\[
 F^o(v_+)\geq p_+.
\]
Let
\[
 w=\min\{1,v_++\tau\}.
\]
Applying~\eqref{eq:cdftransport} at $v=v_+$ gives
\[
 \widehat F(w)
 \geq F^o(v_+)-\beta
 \geq p_+-\beta
 =1-\pi_n(\delta).
\]
Therefore, the probability that a new query has loss one
under the estimated rule at weight $w$ satisfies
\[
 \Pp(\widehat H>w)\leq\pi_n(\delta).
\]

Let
\[
 N_w=\sum_{i=1}^n\ind\{H_i>w\}
\]
denote the number of calibration queries with loss one
at weight $w$. Since the calibration observations are
iid conditional on the fitted components,
\[
 N_w\sim\mathrm{Bin}(n,1-\widehat F(w)).
\]
Because $1-\widehat F(w)\leq\pi_n(\delta)$ and the
binomial distribution is stochastically increasing
in its success probability,
\[
\begin{aligned}
 \Pp(N_w\leq\ell_n)
 &\geq
 \Pp\{\mathrm{Bin}(n,\pi_n(\delta))\leq\ell_n\}\geq1-\delta,
\end{aligned}
\]
where the last inequality follows from~\eqref{eq:pin}.

The event $N_w\leq\ell_n=n-k_n$ is equivalent to
having at least $k_n$ calibration scores no greater
than $w$. Hence,
\[
 N_w\leq\ell_n
 \quad\Longleftrightarrow\quad
 H_{(k_n)}\leq w.
\]
Since $\alpha\geq1/(n+1)$ ensures that $k_n\leq n$,
we obtain
\[
 \Pp\bigl(\widehat u\leq
          \min\{1,v_++\tau\}\bigr)\geq1-\delta.
\]
In particular, for the miss loss, the calibrated weight
is finite on this event, so the rule is issued.
 
For any $u\in[0,1]$, the upper inclusion
in~\eqref{eq:sandwich} implies that
\[
 \widehat A_u(X)\subseteq
 A^o_{\min\{1,u+\tau\}}(X),
 \qquad X\notin\mathcal E.
\]
Since model costs are nonnegative, it follows that
\[
 b_X(\widehat A_u(X)\cap\M)
 \leq
 b_X(A^o_{\min\{1,u+\tau\}}(X)\cap\M)
\]
outside the exceptional set. On $\mathcal E$, the cost
of any selected set is bounded by $B$. Therefore,
\[
\begin{aligned}
 C(\widehat A_u)
 &\leq
 \E\left[
 b_X(A^o_{\min\{1,u+\tau\}}(X)\cap\M)
 \ind\{X\notin\mathcal E\}
 \right]\\
 &\qquad+B\Pp(X\in\mathcal E)\\
 &\leq B^o(\min\{1,u+\tau\})+B\beta.
\end{aligned}
\]
This inequality holds for every $u\in[0,1]$ and hence
also for the calibrated weight $\widehat u$ whenever
it is finite.

From the previous discussion, with probability at least $1-\delta$,
\[
 \widehat u\leq\min\{1,v_++\tau\}.
\]
Moreover, $B^o(u)$ is nondecreasing in $u$ because
the oracle sets are nested and the costs are nonnegative.
Combining these observations yields
\[
\begin{aligned}
 C(\widehat A_{\widehat u})
 &\leq B^o(\min\{1,\widehat u+\tau\})+B\beta\\
 &\leq B^o(\min\{1,v_++2\tau\})+B\beta,
\end{aligned}
\]
establishing~\eqref{eq:transport}.
\end{proof}

\section{Model and Implementation Details}
\label{app:model-details}

\subsection{Link Copulas}\label{app:factor}

We consider Gaussian, Clayton, and survival Gumbel linking
copulas. These families provide different dependence structures
with one parameter per model and tractable conditional
distribution functions. The Gaussian copula captures dependence
without tail dependence, whereas the Clayton and survival
Gumbel copulas accommodate different forms of lower-tail
dependence, allowing failures to cluster on particularly
difficult queries. This choice balances model flexibility
and computational tractability. Their conditional distribution functions
$C_{j\mid W}(u\mid w)=\partial C_j(u,w)/\partial w$
are given by
\begin{align*}
 \text{Gaussian},\quad \rho\in[0,1):\qquad
 &C_{j\mid W}(u\mid w)
 =\Phi\left(
 \frac{\Phi^{-1}(u)-\rho\Phi^{-1}(w)}
 {\sqrt{1-\rho^2}}
 \right),\\
 \text{Clayton},\quad \theta>0:\qquad
 &C_{j\mid W}(u\mid w)
 =\left\{1+w^\theta(u^{-\theta}-1)\right\}^{-1-1/\theta},\\
 \text{Survival Gumbel},\quad \theta\geq1:\qquad
 &C_{j\mid W}(u\mid w)
 =1-\frac{G(\bar u,\bar w)
 \{a^\theta+b^\theta\}^{1/\theta-1}b^{\theta-1}}
 {\bar w},
\end{align*}
where $\bar u=1-u$, $\bar w=1-w$, $a=-\log\bar u$,
$b=-\log\bar w$, and
\[
 G(\bar u,\bar w)
 =\exp\left[-\{a^\theta+b^\theta\}^{1/\theta}\right].
\]

The three families are stochastically increasing for the
specified parameter ranges \citep{joe2014}. Their Kendall's
$\tau$ and lower tail dependence coefficients $\lambda_L$
are summarized below:
\[
\begin{array}{lcc}
\hline
\text{Family} & \text{Kendall's }\tau & \lambda_L\\
\hline
\text{Gaussian} & 2\arcsin(\rho)/\pi & 0\\
\text{Clayton} & \theta/(\theta+2) & 2^{-1/\theta}\\
\text{Survival Gumbel} & 1-1/\theta & 2-2^{1/\theta}\\
\hline
\end{array}
\]
All three families include independence, either directly
or as a limiting case. The Clayton and survival Gumbel
links further allow failures to cluster at small values
of the common factor, corresponding to difficult queries.

\subsection{Penalized EM Estimation}\label{app:em}

\paragraph{Numerical Integration.}\label{app:numeval}
Let $0=t_0<\cdots<t_K=1$ be an integration grid with widths
$\lambda_k=t_k-t_{k-1}$ and midpoints $s_k=(t_{k-1}+t_k)/2$.
We approximate~\eqref{eq:gauss} by
\begin{equation}\label{eq:fc}
 \qhat_x(S)=\sum_{k=1}^K\lambda_k
 \prod_{j\in S}\widehat\pi_j(s_k;x).
\end{equation}
We use a geometric grid near zero to capture joint failures
on particularly difficult queries. Since the weights are
positive and sum to one, the approximation preserves
monotonicity under set inclusion.

We estimate the link parameters by maximizing the
penalized log-likelihood in~\eqref{eq:lik}.
Using the integration grid defined above, the
unpenalized log-likelihood is approximated by
\[
 \ell_K(\theta)=
 \sum_{i=1}^{n_d}\log\left[
 \sum_{k=1}^K\lambda_k
 \prod_{j=1}^m
 \pi_{ij}(s_k;\theta_j)^{D_{ij}}
 \{1-\pi_{ij}(s_k;\theta_j)\}^{1-D_{ij}}
 \right],
\]
where
\[
 \pi_{ij}(s_k;\theta_j)
 =C_{j\mid W}(\widehat v_j(x_i)\mid s_k;\theta_j).
\]
The resulting penalized objective is
\[
 \ell_{\omega,K}(\theta)
 =\ell_K(\theta)
 -\omega\sum_{j=1}^m
 \{\tau(\theta_j)-\bar\tau(\theta)\}^2,
\]
where $\bar\tau(\theta)=m^{-1}\sum_{j=1}^m\tau(\theta_j)$.

\paragraph{E-step.}
Given the current parameter vector $\theta'$, compute
the posterior probability that the latent factor for
query $i$ is at grid node $s_k$:
\[
 \gamma_{ik}=
 \frac{
 \lambda_k\prod_{j=1}^m
 \pi_{ij}(s_k;\theta'_j)^{D_{ij}}
 \{1-\pi_{ij}(s_k;\theta'_j)\}^{1-D_{ij}}
 }{
 \sum_{\ell=1}^K\lambda_\ell\prod_{j=1}^m
 \pi_{ij}(s_\ell;\theta'_j)^{D_{ij}}
 \{1-\pi_{ij}(s_\ell;\theta'_j)\}^{1-D_{ij}}
 }.
\]

\paragraph{M-step.}
Let $\bar\tau'=\bar\tau(\theta')$. Holding the posterior
weights and $\bar\tau'$ fixed, update each link parameter
$\theta_j$ by maximizing
\[
\begin{aligned}
 &\sum_{i=1}^{n_d}\sum_{k=1}^K\gamma_{ik}
 \bigl[
 D_{ij}\log\pi_{ij}(s_k;\theta_j)\\
 &\qquad\qquad+
 (1-D_{ij})\log\{1-\pi_{ij}(s_k;\theta_j)\}
 \bigr]
 -\omega\{\tau(\theta_j)-\bar\tau'\}^2.
\end{aligned}
\]
The M-step thus separates into $m$ one-dimensional
optimizations. The E-step requires $O(n_dmK)$ operations,
and each evaluation of the model-specific M-step
objective requires $O(n_dK)$ operations.

\paragraph{Monotone Ascent.}
Let $Q(\theta\mid\theta')$ denote the expected
complete-data log-likelihood given the posterior weights
at $\theta'$. By the EM inequality,
\[
 \ell_K(\theta)-\ell_K(\theta')
 \geq Q(\theta\mid\theta')-Q(\theta'\mid\theta').
\]
Since the mean minimizes the sum of squared deviations,
\[
 \sum_{j=1}^m\{\tau(\theta_j)-\bar\tau(\theta)\}^2
 \leq
 \sum_{j=1}^m\{\tau(\theta_j)-\bar\tau'\}^2,
\]
with equality at $\theta=\theta'$.

Define
\[
 G(\theta\mid\theta')
 =Q(\theta\mid\theta')
 -\omega\sum_{j=1}^m
 \{\tau(\theta_j)-\bar\tau'\}^2.
\]
Combining the two inequalities gives
\[
 \ell_{\omega,K}(\theta)-\ell_{\omega,K}(\theta')
 \geq
 G(\theta\mid\theta')-G(\theta'\mid\theta').
\]
Consequently, any M-step update that increases
$G(\theta\mid\theta')$ cannot decrease the penalized
objective $\ell_{\omega,K}$ \citep{green1990}.  The penalty weight and linking copula family are selected
by the unpenalized log-likelihood on the validation sample.
\section{Experimental Details and Additional Results}\label{app:experiments}
\subsection{Setup}

\paragraph{Benchmarks.}
RouterEval provides 541 instruction-following queries
(\texttt{ifeval}). In each repetition, we randomly draw
a pool of $m\in\{10,20,50,100\}$ models from the leaderboard
and assign unit costs to model calls. \mbox{RouterBench} provides recorded correctness and
inference costs for 11 models. We consider five tasks:
MMLU (14{,}042 queries across 57 subjects), ARC-Challenge
(1{,}470), HellaSwag (10{,}042), Winogrande (1{,}267),
and MBPP (427). We exclude GSM8K after identifying that
its common few-shot preamble exceeds the encoder's
256-token input limit, resulting in identical query
embeddings.

\paragraph{Data Splits.}
In each repetition, all methods use the same model pool
and the same router, design, validation, calibration,
and test splits. For \texttt{ifeval}, the five samples
contain 108, 162, 81, 108, and 82 queries, respectively.

\paragraph{Router and Cost Estimation.}
We estimate the marginal failure probabilities using the
smoothed failure frequencies among the $k=40$ nearest
queries in the router sample. We use the released
RouterEval embeddings and the same encoder
(mDeBERTa-v3-base, with mean pooling and inputs truncated
to 256 tokens) for \mbox{RouterBench}.
On \mbox{RouterBench}, where response costs are unknown
before inference, we estimate $\widehat c_j(x)$ by the
mean recorded cost of model $j$ among the nearest
router-sample queries. The factor-copula and independence
variants share the same margins and predicted costs.

\paragraph{Methods.}
We compare the following routing policies. Unless otherwise
specified, \method{}, \methodF{}, and independence use the
LG depth rule.

\begin{itemize}
\item \method{}: our proposed method, which estimates joint
failure probabilities using the factor copula and selects
the model order on validation data from the factor-based
greedy order and the design-fitted order of
\citet{kasa2026}. Both candidate orders start with the
router's top-ranked model and use the same joint failure
estimates and depth rule.

\item \methodF{}: an ablation of \method{} that always
uses the factor-based greedy order.

\item \emph{Independence}: estimates joint failure
probabilities by
$\qhat_x(S)=\prod_{j\in S}\widehat v_j(x)$, using the
same margins as \method{}. Models are ordered by
increasing marginal failure probability.

\item \emph{Counting}: the method of \citet{mmt2026},
which constructs query-specific orders using pairwise
co-failure counts. We use its released implementation;
the reported call counts refer to the calibrated sets.

\item \emph{CopRoute}: the default CopRoute-Ind policy of
\citet{kasa2026}, which estimates a common order from
design-sample co-failures and determines the depth
using independence-based joint failure probabilities
($h=0$).

\item \emph{\mbox{RACER-G}}: the greedy routing policy
of \citet{hao2026}, based on marginal model scores.
\end{itemize}

\paragraph{Implementation and Tuning.}
For the factor copula, we consider Gaussian, Clayton,
and survival Gumbel links with penalty weights
$\omega\in\{0,10,100\}$. Both the link family and the
penalty weight are selected by validation log-likelihood.
Numerical integration uses a geometric grid with eight
nodes per decade down to $10^{-40}$. Risk reductions are
computed by summing nonnegative increments directly to
avoid numerical cancellation; all affected methods were
rerun with this implementation.

For each loss function, risk target, cost definition,
and depth rule, \method{} selects the candidate order
with the lower cost after preliminary calibration on
the validation sample. If only one candidate produces
a valid rule, that candidate is selected. Ties and
cases in which neither candidate produces a rule
favor the factor-based order. The selected order
is fixed before calibration on the separate
calibration sample.

The smoothing parameter of Counting is selected on
validation data to minimize the number of calls among
configurations satisfying the risk target, or to minimize
risk if none satisfies the target. The CopRoute baseline
in the reported tables is CopRoute-Ind, without
dependence-adjustment tuning. For the augmented loss,
the baselines are evaluated with the null action.

To assess the contribution of learning dependence among
model failures, we independently permute each model's
failure indicators across the design queries and refit
the factor copula. The validation and calibration
samples remain unchanged.
\paragraph{Evaluation Protocol.}
Our primary evaluation criterion is the mean test cost
under the augmented loss at $\alpha=0.05$, measured by
the number of model calls on \texttt{ifeval} and dollar
costs on \mbox{RouterBench}. We conduct paired Wilcoxon
signed-rank tests over 20 repetitions, with Holm adjustment
across tasks or model pools within each comparison.

The primary comparisons assess dependence modeling by
comparing \methodF{} with independence, Counting, and
CopRoute, and cost-aware depth selection by comparing
LG with CT on \mbox{RouterBench}. For the permutation
control, we use a descriptive criterion: the savings over
independence with the original design labels must be positive,
and those after permutation must be at most one third of
the original savings. Comparisons across link families,
additional risk targets, miss loss, CT under unit costs,
and \mbox{RACER-G} are secondary analyses.

We report realized test risks with standard errors
over repetitions and flag values exceeding the target
by more than two standard errors. For the miss loss,
we report issuance frequencies and evaluate paired
cost differences over the common issued repetitions.

\paragraph{Goodness of Fit.} For a pool of $m$ models, we select the
$\min\{200,\binom{m}{2}\}$ pairs and
$\min\{200,\binom{m}{3}\}$ triples with the highest
co-failure frequencies in the design sample.
For each selected subset $S$, we compare its observed
joint failure frequency with the mean estimated probability
$\qhat_x(S)$ over the validation queries.  

To assess the adequacy of the one-factor structure, we
also examine residual dependence using the local-dependence
diagnostic of item response theory \citep{chen1997}.
For each validation query, let $\widehat w_i$ be the
posterior mean of $W$ given the observed failure vector.
We compute the correlations of the residuals
$D_{ij}-\widehat\pi_j(\widehat w_i;x_i)$ across validation
queries for the selected pairs. Absolute residual correlations
above $0.2$ are used as a descriptive indicator of dependence
 not captured by the common factor. 
\paragraph{Computational Cost.}
All experiments use released benchmark records without
invoking the language models. The computations were
performed on a laptop with an 8-core Apple-silicon
processor, using one CPU core per job. For the model
pools and tasks considered, each EM iteration takes
less than one second, while model ordering and depth
selection require only a few milliseconds per query.
Query embeddings are computed using the laptop's GPU.

\subsection{Effect of Tail Dependence on Joint Failure Estimation}
\label{app:tailsim}
We generate $n_d=600$ synthetic observations with $m=20$
models. For each model $j$, we independently draw
$a_j\sim N(-0.3,0.6^2)$ and Kendall's $\tau_j\sim
\mathrm{Unif}(0.2,0.6)$, and set the Clayton link parameter
to $\theta_j=2\tau_j/(1-\tau_j)$. These model-specific
parameters are held fixed throughout the simulation.

For each observation $i$, we generate independently
$X_i\sim N(0,1)$ and $W_i\sim\mathrm{Unif}(0,1)$.
The marginal failure probability of model $j$ is
\[
 v_j(X_i)=\frac{1}{1+\exp[-(a_j+0.8X_i)]}.
\]
Conditional on $(X_i,W_i)$, we generate independent
failure indicators
\[
 D_{ij}\sim\mathrm{Bernoulli}
 \left(C_{j\mid W}(v_j(X_i)\mid W_i;\theta_j)\right),
 \qquad j=1,\ldots,m.
\]
Sharing the same latent factor $W_i$ across models induces
dependence among their failures. We then fit one-factor
copulas with Clayton and Gaussian links to the generated
failure vectors using the proposed EM algorithm.

\begin{table}[htbp]
\centering
\caption{Joint failure probabilities under Clayton-generated
dependence for a query with all failure margins equal to $0.3$.}
\label{tab:tailsim}
\begin{tabular}{crrr}
\toprule
Number of models & Reference & Clayton fit & Gaussian fit\\
\midrule
1  & 0.299 & 0.299 & 0.300\\
5  & 0.032 & 0.039 & 0.021\\
10 & 0.015 & 0.020 & 0.0041\\
20 & 0.013 & 0.017 & 0.0022\\
\bottomrule
\end{tabular}
\end{table}

Table~\ref{tab:tailsim} shows that the differences between
the two fitted copulas increase as the
number of selected models increases. For sets of 10 and
20 models, the Gaussian specification underestimates
the reference joint failure probabilities by factors of
approximately 3.7 and 5.9, respectively. The Clayton
specification provides considerably closer estimates.
This illustrates the importance of accommodating
lower-tail dependence when estimating joint failure
probabilities for large model sets.
\subsection{Additional Results}\label{app:results}
 
\paragraph{Routing Cost.}
Tables~\ref{tab:app-cost-aug} and~\ref{tab:app-cost-miss}
report the complete cost results under the augmented
and miss losses, respectively, across all risk targets.
Under the miss loss, among the 20 settings with reported
costs, \method{} achieves lower mean costs than
independence, Counting, CopRoute, and \mbox{RACER-G}
in 18, 18, 16, and 20 settings, respectively.
In particular, on \texttt{ifeval} with $m=100$ and
$\alpha=0.02$, \method{} requires an average of
31.79 calls, compared with 57.58 under independence
and 57.16 under CopRoute, over the nine repetitions
in which a routing rule is issued.

\begin{table}[htb!]
\caption{Mean test cost under the augmented loss, with
standard errors over 20 repetitions in parentheses.
Costs are measured in calls per query on \texttt{ifeval}
and dollars per 1,000 queries on \mbox{RouterBench}.}
\label{tab:app-cost-aug}
\centering\small
\setlength{\tabcolsep}{3pt}
\begin{tabular}{@{}clccccccccc@{}}
\toprule
 & & \multicolumn{2}{c}{Indep.} & \multicolumn{2}{c}{\method{}} & \multicolumn{2}{c}{\methodF{}} & & & \\
\cmidrule(lr){3-4}\cmidrule(lr){5-6}\cmidrule(lr){7-8}
$\alpha$ & Benchmark & LG & CT & LG & CT & LG & CT & Counting & CopRoute & \mbox{RACER-G}\\
\midrule
0.02 & \texttt{ifeval}, $m=10$ & 5.99 (0.42) & 5.98 (0.41) & 5.50 (0.43) & 5.66 (0.44) & 5.54 (0.41) & 5.61 (0.43) & 6.20 (0.44) & 5.75 (0.41) & 7.12 (0.34)\\
0.02 & \texttt{ifeval}, $m=20$ & 9.82 (0.75) & 9.82 (0.75) & 10.08 (0.62) & 10.38 (0.61) & 10.07 (0.74) & 10.10 (0.77) & 11.48 (0.85) & 9.96 (0.57) & 13.31 (0.59)\\
0.02 & \texttt{ifeval}, $m=50$ & 23.85 (2.74) & 23.77 (2.72) & 18.90 (1.52) & 18.82 (1.66) & 17.38 (1.45) & 17.48 (1.45) & 20.80 (2.12) & 21.86 (2.80) & 34.30 (1.67)\\
0.02 & \texttt{ifeval}, $m=100$ & 37.91 (4.84) & 37.87 (4.81) & 24.57 (3.65) & 24.30 (3.86) & 20.60 (1.64) & 20.80 (1.69) & 27.02 (2.85) & 33.93 (4.77) & 58.22 (4.17)\\
0.02 & MMLU & 3.47 (0.02) & 3.88 (0.02) & 1.93 (0.02) & 2.51 (0.05) & 1.95 (0.01) & 2.20 (0.02) & 3.97 (0.04) & 2.61 (0.06) & 4.27 (0.01)\\
0.02 & ARC-C & 1.73 (0.11) & 1.83 (0.11) & 1.19 (0.06) & 1.40 (0.06) & 1.20 (0.05) & 1.34 (0.06) & 1.76 (0.09) & 1.66 (0.09) & 2.47 (0.09)\\
0.02 & HellaSwag & 3.87 (0.07) & 4.81 (0.08) & 2.53 (0.03) & 3.00 (0.12) & 3.43 (0.07) & 4.20 (0.07) & 5.28 (0.06) & 2.86 (0.09) & 6.49 (0.02)\\
0.02 & Winogrande & 1.34 (0.02) & 1.47 (0.01) & 0.61 (0.01) & 0.61 (0.01) & 0.94 (0.09) & 0.97 (0.08) & 0.60 (0.01) & 0.59 (0.00) & 1.49 (0.01)\\
0.02 & MBPP & 18.75 (0.50) & 20.09 (0.36) & 16.78 (0.73) & 17.58 (0.67) & 17.70 (0.59) & 18.34 (0.52) & 19.50 (0.47) & 17.23 (0.92) & 21.48 (0.17)\\
\midrule
0.05 & \texttt{ifeval}, $m=10$ & 3.58 (0.31) & 3.59 (0.32) & 3.71 (0.34) & 3.63 (0.32) & 3.56 (0.29) & 3.48 (0.27) & 3.63 (0.30) & 3.55 (0.25) & 5.38 (0.27)\\
0.05 & \texttt{ifeval}, $m=20$ & 4.63 (0.35) & 4.61 (0.35) & 4.68 (0.37) & 4.65 (0.38) & 4.49 (0.34) & 4.45 (0.34) & 5.28 (0.52) & 4.78 (0.38) & 9.96 (0.57)\\
0.05 & \texttt{ifeval}, $m=50$ & 8.46 (1.05) & 8.46 (1.06) & 7.83 (0.66) & 7.77 (0.66) & 8.36 (0.91) & 8.28 (0.93) & 9.06 (0.97) & 7.79 (0.73) & 18.93 (2.20)\\
0.05 & \texttt{ifeval}, $m=100$ & 9.65 (1.24) & 9.64 (1.24) & 8.51 (0.96) & 8.87 (0.98) & 8.62 (1.06) & 8.48 (1.08) & 8.02 (0.81) & 8.83 (1.00) & 21.91 (3.53)\\
0.05 & MMLU & 2.57 (0.03) & 3.09 (0.03) & 1.60 (0.01) & 1.91 (0.05) & 1.63 (0.01) & 1.79 (0.01) & 2.95 (0.06) & 2.02 (0.05) & 4.16 (0.02)\\
0.05 & ARC-C & 0.91 (0.01) & 0.97 (0.03) & 0.90 (0.01) & 0.92 (0.01) & 0.89 (0.01) & 0.92 (0.01) & 0.95 (0.03) & 0.93 (0.01) & 1.10 (0.07)\\
0.05 & HellaSwag & 2.29 (0.03) & 2.60 (0.03) & 1.89 (0.02) & 2.42 (0.03) & 2.18 (0.03) & 2.54 (0.02) & 2.33 (0.01) & 2.35 (0.00) & 3.85 (0.09)\\
0.05 & Winogrande & 1.04 (0.02) & 1.19 (0.03) & 0.57 (0.01) & 0.58 (0.00) & 0.81 (0.08) & 0.85 (0.08) & 0.58 (0.01) & 0.57 (0.00) & 1.26 (0.02)\\
0.05 & MBPP & 13.90 (0.65) & 15.32 (0.71) & 11.98 (0.58) & 15.20 (0.67) & 13.44 (0.71) & 14.97 (0.65) & 15.32 (0.67) & 13.74 (1.08) & 21.37 (0.17)\\
\midrule
0.10 & \texttt{ifeval}, $m=10$ & 2.02 (0.20) & 2.07 (0.19) & 2.04 (0.17) & 2.01 (0.17) & 2.04 (0.17) & 2.02 (0.17) & 2.14 (0.17) & 2.10 (0.15) & 4.01 (0.31)\\
0.10 & \texttt{ifeval}, $m=20$ & 2.28 (0.15) & 2.26 (0.14) & 2.35 (0.22) & 2.29 (0.21) & 2.27 (0.15) & 2.24 (0.15) & 2.36 (0.21) & 2.36 (0.18) & 5.51 (0.52)\\
0.10 & \texttt{ifeval}, $m=50$ & 3.28 (0.39) & 3.26 (0.39) & 2.93 (0.20) & 2.92 (0.23) & 3.11 (0.37) & 3.12 (0.39) & 3.21 (0.27) & 3.14 (0.32) & 5.87 (0.54)\\
0.10 & \texttt{ifeval}, $m=100$ & 3.09 (0.29) & 3.09 (0.29) & 3.02 (0.35) & 3.06 (0.36) & 3.26 (0.37) & 3.27 (0.38) & 3.07 (0.27) & 3.23 (0.33) & 5.59 (0.62)\\
0.10 & MMLU & 1.62 (0.02) & 1.98 (0.03) & 1.37 (0.01) & 1.60 (0.02) & 1.39 (0.01) & 1.60 (0.01) & 1.71 (0.05) & 1.63 (0.02) & 3.53 (0.03)\\
0.10 & ARC-C & 0.82 (0.01) & 0.89 (0.00) & 0.82 (0.01) & 0.89 (0.00) & 0.82 (0.01) & 0.89 (0.00) & 0.85 (0.01) & 0.92 (0.00) & 0.91 (0.01)\\
0.10 & HellaSwag & 1.63 (0.02) & 1.92 (0.02) & 1.62 (0.02) & 1.86 (0.02) & 1.62 (0.02) & 1.86 (0.02) & 1.88 (0.02) & 2.25 (0.00) & 2.23 (0.02)\\
0.10 & Winogrande & 0.70 (0.02) & 0.81 (0.03) & 0.52 (0.00) & 0.59 (0.03) & 0.62 (0.04) & 0.67 (0.05) & 0.55 (0.00) & 0.55 (0.00) & 0.88 (0.03)\\
0.10 & MBPP & 10.83 (0.60) & 11.68 (0.49) & 9.35 (0.51) & 12.11 (0.67) & 10.44 (0.65) & 11.98 (0.58) & 12.64 (0.54) & 11.82 (1.10) & 20.85 (0.29)\\
\bottomrule
\end{tabular}

\end{table}

\begin{table}[htb!]
\caption{Mean test cost under the miss loss.
Costs and standard errors are computed over repetitions
in which a routing rule is issued. Brackets indicate
the number of such repetitions when fewer than 20;
`--' indicates that no rule is issued.}
\label{tab:app-cost-miss}
\centering\small
\setlength{\tabcolsep}{3pt}
\begin{tabular}{@{}clccccccccc@{}}
\toprule
 & & \multicolumn{2}{c}{Indep.} & \multicolumn{2}{c}{\method{}} & \multicolumn{2}{c}{\methodF{}} & & & \\
\cmidrule(lr){3-4}\cmidrule(lr){5-6}\cmidrule(lr){7-8}
$\alpha$ & Benchmark & LG & CT & LG & CT & LG & CT & Counting & CopRoute & \mbox{RACER-G}\\
\midrule
0.02 & \texttt{ifeval}, $m=10$ & -- & -- & -- & -- & -- & -- & -- & -- & --\\
0.02 & \texttt{ifeval}, $m=20$ & -- & -- & -- & -- & -- & -- & -- & -- & --\\
0.02 & \texttt{ifeval}, $m=50$ & 33.36 (5.26) [5] & 33.34 (5.23) [5] & 24.22 (2.76) [5] & 25.37 (4.87) [5] & 24.22 (2.76) [5] & 25.37 (4.87) [5] & 27.32 (4.56) [5] & 25.47 (8.56) [5] & 33.59 (4.63) [5]\\
0.02 & \texttt{ifeval}, $m=100$ & 57.58 (9.46) [9] & 57.47 (9.49) [9] & 31.79 (4.95) [9] & 35.95 (8.04) [9] & 31.79 (4.95) [9] & 35.95 (8.04) [9] & 43.45 (9.79) [9] & 57.16 (11.41) [9] & 60.47 (7.77) [9]\\
0.02 & MMLU & -- & -- & -- & -- & -- & -- & -- & -- & --\\
0.02 & ARC-C & 2.27 (0.09) [17] & 2.39 (0.08) [17] & 1.60 (0.14) [17] & 1.92 (0.13) [17] & 1.60 (0.14) [17] & 1.83 (0.12) [17] & 2.13 (0.10) [17] & 2.22 (0.12) [17] & 2.40 (0.09) [17]\\
0.02 & HellaSwag & -- & -- & -- & -- & -- & -- & -- & -- & --\\
0.02 & Winogrande & 1.34 (0.02) & 1.47 (0.01) & 0.61 (0.01) & 0.62 (0.01) & 0.94 (0.09) & 1.04 (0.08) & 0.60 (0.01) & 0.59 (0.00) & 1.49 (0.01)\\
0.02 & MBPP & -- & -- & -- & -- & -- & -- & -- & -- & --\\
\midrule
0.05 & \texttt{ifeval}, $m=10$ & -- & -- & -- & -- & -- & -- & -- & -- & --\\
0.05 & \texttt{ifeval}, $m=20$ & 11.30 (2.24) [4] & 10.59 (1.93) [4] & 12.65 (1.17) [4] & 12.21 (2.46) [4] & 12.65 (1.17) [4] & 12.21 (2.46) [4] & 13.64 (2.29) [4] & 11.45 (1.46) [4] & 13.35 (2.46) [4]\\
0.05 & \texttt{ifeval}, $m=50$ & 20.31 (2.94) [19] & 20.51 (2.99) [19] & 17.81 (2.53) [19] & 20.09 (3.07) [19] & 17.56 (2.49) [19] & 20.28 (3.04) [19] & 19.60 (2.97) [19] & 19.85 (2.92) [19] & 20.99 (2.88) [19]\\
0.05 & \texttt{ifeval}, $m=100$ & 21.28 (4.42) [19] & 21.22 (4.39) [19] & 16.33 (2.80) [19] & 16.20 (2.93) [19] & 12.46 (1.73) [19] & 12.98 (1.96) [19] & 15.97 (2.87) [19] & 18.00 (4.02) [19] & 22.62 (4.45) [19]\\
0.05 & MMLU & 4.08 (0.05) [17] & 4.33 (0.03) [17] & 2.97 (0.12) [17] & 3.92 (0.08) [17] & 3.00 (0.14) [17] & 3.92 (0.07) [17] & 4.40 (0.02) [17] & 3.57 (0.12) [17] & 4.26 (0.02) [17]\\
0.05 & ARC-C & 1.00 (0.03) & 1.09 (0.05) & 0.95 (0.02) & 0.97 (0.03) & 0.93 (0.02) & 0.97 (0.03) & 0.97 (0.03) & 1.00 (0.05) & 1.10 (0.07)\\
0.05 & HellaSwag & 3.38 (0.08) & 4.28 (0.09) & 2.38 (0.04) & 2.75 (0.07) & 3.05 (0.07) & 3.72 (0.09) & 4.43 (0.14) & 2.67 (0.06) & 3.86 (0.09)\\
0.05 & Winogrande & 1.04 (0.02) & 1.19 (0.03) & 0.57 (0.01) & 0.58 (0.00) & 0.81 (0.08) & 0.85 (0.08) & 0.58 (0.01) & 0.57 (0.00) & 1.26 (0.02)\\
0.05 & MBPP & -- & -- & -- & -- & -- & -- & -- & -- & --\\
\midrule
0.10 & \texttt{ifeval}, $m=10$ & 5.66 (0.74) [13] & 5.56 (0.65) [13] & 5.39 (0.73) [13] & 5.67 (0.74) [13] & 5.50 (0.69) [13] & 5.74 (0.74) [13] & 5.98 (0.77) [13] & 5.43 (0.67) [13] & 5.61 (0.71) [13]\\
0.10 & \texttt{ifeval}, $m=20$ & 5.74 (0.83) [18] & 5.86 (0.86) [18] & 5.49 (0.78) [18] & 6.62 (1.01) [18] & 5.95 (0.92) [18] & 6.87 (1.01) [18] & 6.09 (0.96) [18] & 5.17 (0.61) [18] & 6.12 (0.82) [18]\\
0.10 & \texttt{ifeval}, $m=50$ & 5.24 (0.64) & 5.23 (0.64) & 4.64 (0.53) & 4.55 (0.49) & 4.93 (0.60) & 5.00 (0.68) & 5.23 (0.62) & 5.11 (0.49) & 5.87 (0.54)\\
0.10 & \texttt{ifeval}, $m=100$ & 4.52 (0.55) & 4.55 (0.56) & 4.50 (0.58) & 4.56 (0.60) & 4.47 (0.52) & 4.44 (0.51) & 4.88 (0.77) & 4.54 (0.61) & 5.59 (0.62)\\
0.10 & MMLU & 2.46 (0.04) & 2.95 (0.04) & 1.57 (0.01) & 2.17 (0.04) & 1.60 (0.01) & 2.20 (0.03) & 2.73 (0.07) & 1.96 (0.04) & 3.60 (0.04)\\
0.10 & ARC-C & 0.83 (0.01) & 0.89 (0.00) & 0.83 (0.01) & 0.89 (0.00) & 0.83 (0.01) & 0.89 (0.00) & 0.85 (0.01) & 0.92 (0.00) & 0.91 (0.01)\\
0.10 & HellaSwag & 1.77 (0.02) & 2.20 (0.02) & 1.71 (0.02) & 2.06 (0.02) & 1.74 (0.02) & 2.09 (0.02) & 2.04 (0.02) & 2.28 (0.01) & 2.23 (0.02)\\
0.10 & Winogrande & 0.70 (0.02) & 0.82 (0.03) & 0.52 (0.00) & 0.56 (0.00) & 0.62 (0.04) & 0.67 (0.05) & 0.55 (0.00) & 0.55 (0.00) & 0.88 (0.03)\\
0.10 & MBPP & 17.16 (2.21) [3] & 17.70 (2.06) [3] & 14.48 (1.38) [3] & 17.90 (1.09) [3] & 14.48 (1.38) [3] & 17.90 (1.09) [3] & 17.18 (1.66) [3] & 15.77 (2.52) [3] & 19.75 (1.11) [3]\\
\bottomrule
\end{tabular}

\end{table}

 \paragraph{Realized Risk.}
Table~\ref{tab:app-risk} reports the realized test losses
under both loss functions across all risk targets.
Under the augmented loss, only 3 of the 189 entries
exceed the target by more than two standard errors,
all on Winogrande at $\alpha=0.10$.
Under the miss loss, 17 of the 140 reported entries
are flagged, primarily in settings with few repetitions
in which a routing rule is issued.
These miss-loss estimates are conditional on issuance,
whereas the guarantee in~\eqref{eq:validity} is unconditional
on issuance.

\begin{table}[htb!]
\caption{Mean realized test loss for the methods in
Table~\ref{tab:e1}, with standard errors in parentheses.
For the miss loss, results are averaged over repetitions
in which a routing rule is issued. An asterisk indicates
that the mean loss exceeds $\alpha$ by more than two
standard errors; `--' indicates that no rule is issued.}
\label{tab:app-risk}
\centering\small\setlength{\tabcolsep}{3pt}
\begin{tabular}{@{}lclccccccc@{}}
\toprule
 & & & Indep. & \method{} & \multicolumn{2}{c}{\methodF{}} & & & \\
\cmidrule(lr){6-7}
Loss & $\alpha$ & Benchmark & LG & LG & LG & CT & Counting & CopRoute & \mbox{RACER-G}\\
\midrule
augmented & 0.02 & \texttt{ifeval}, $m=10$ & 0.018 (0.004) & 0.021 (0.003) & 0.021 (0.004) & 0.021 (0.003) & 0.018 (0.004) & 0.024 (0.004) & 0.023 (0.005)\\
augmented & 0.02 & \texttt{ifeval}, $m=20$ & 0.014 (0.003) & 0.011 (0.003) & 0.012 (0.004) & 0.012 (0.003) & 0.013 (0.003) & 0.012 (0.003) & 0.014 (0.003)\\
augmented & 0.02 & \texttt{ifeval}, $m=50$ & 0.016 (0.003) & 0.020 (0.005) & 0.020 (0.005) & 0.019 (0.004) & 0.017 (0.004) & 0.016 (0.004) & 0.015 (0.003)\\
augmented & 0.02 & \texttt{ifeval}, $m=100$ & 0.023 (0.004) & 0.024 (0.006) & 0.026 (0.005) & 0.026 (0.005) & 0.019 (0.004) & 0.021 (0.004) & 0.023 (0.004)\\
augmented & 0.02 & MMLU & 0.020 (0.001) & 0.020 (0.001) & 0.020 (0.001) & 0.019 (0.001) & 0.019 (0.001) & 0.020 (0.001) & 0.020 (0.001)\\
augmented & 0.02 & ARC-C & 0.017 (0.002) & 0.018 (0.002) & 0.017 (0.002) & 0.017 (0.002) & 0.014 (0.002) & 0.013 (0.002) & 0.016 (0.002)\\
augmented & 0.02 & HellaSwag & 0.020 (0.001) & 0.021 (0.001) & 0.020 (0.001) & 0.020 (0.001) & 0.019 (0.001) & 0.021 (0.001) & 0.021 (0.001)\\
augmented & 0.02 & Winogrande & 0.023 (0.003) & 0.022 (0.003) & 0.018 (0.004) & 0.020 (0.004) & 0.024 (0.003) & 0.023 (0.002) & 0.020 (0.003)\\
augmented & 0.02 & MBPP & 0.011 (0.004) & 0.016 (0.007) & 0.009 (0.004) & 0.014 (0.004) & 0.017 (0.006) & 0.011 (0.003) & 0.015 (0.004)\\
\midrule
augmented & 0.05 & \texttt{ifeval}, $m=10$ & 0.043 (0.008) & 0.044 (0.008) & 0.046 (0.007) & 0.045 (0.006) & 0.043 (0.006) & 0.054 (0.006) & 0.049 (0.007)\\
augmented & 0.05 & \texttt{ifeval}, $m=20$ & 0.038 (0.005) & 0.038 (0.005) & 0.043 (0.005) & 0.043 (0.006) & 0.037 (0.005) & 0.043 (0.006) & 0.042 (0.007)\\
augmented & 0.05 & \texttt{ifeval}, $m=50$ & 0.048 (0.005) & 0.047 (0.009) & 0.045 (0.007) & 0.044 (0.007) & 0.043 (0.006) & 0.047 (0.009) & 0.045 (0.007)\\
augmented & 0.05 & \texttt{ifeval}, $m=100$ & 0.049 (0.007) & 0.041 (0.006) & 0.043 (0.007) & 0.045 (0.007) & 0.046 (0.006) & 0.046 (0.006) & 0.053 (0.006)\\
augmented & 0.05 & MMLU & 0.050 (0.002) & 0.049 (0.001) & 0.049 (0.001) & 0.049 (0.002) & 0.048 (0.002) & 0.049 (0.002) & 0.050 (0.002)\\
augmented & 0.05 & ARC-C & 0.047 (0.004) & 0.046 (0.004) & 0.046 (0.004) & 0.044 (0.003) & 0.045 (0.004) & 0.039 (0.003) & 0.044 (0.004)\\
augmented & 0.05 & HellaSwag & 0.050 (0.002) & 0.050 (0.002) & 0.052 (0.002) & 0.051 (0.002) & 0.051 (0.002) & 0.050 (0.002) & 0.050 (0.002)\\
augmented & 0.05 & Winogrande & 0.053 (0.005) & 0.054 (0.005) & 0.052 (0.004) & 0.056 (0.005) & 0.054 (0.004) & 0.049 (0.005) & 0.052 (0.007)\\
augmented & 0.05 & MBPP & 0.046 (0.009) & 0.055 (0.009) & 0.041 (0.009) & 0.050 (0.011) & 0.060 (0.011) & 0.054 (0.010) & 0.048 (0.007)\\
\midrule
augmented & 0.10 & \texttt{ifeval}, $m=10$ & 0.084 (0.009) & 0.084 (0.008) & 0.082 (0.009) & 0.090 (0.009) & 0.092 (0.009) & 0.094 (0.009) & 0.088 (0.011)\\
augmented & 0.10 & \texttt{ifeval}, $m=20$ & 0.096 (0.010) & 0.096 (0.010) & 0.095 (0.011) & 0.100 (0.011) & 0.093 (0.011) & 0.093 (0.010) & 0.085 (0.011)\\
augmented & 0.10 & \texttt{ifeval}, $m=50$ & 0.093 (0.009) & 0.099 (0.008) & 0.105 (0.009) & 0.102 (0.008) & 0.088 (0.009) & 0.085 (0.008) & 0.095 (0.011)\\
augmented & 0.10 & \texttt{ifeval}, $m=100$ & 0.085 (0.009) & 0.094 (0.009) & 0.085 (0.010) & 0.085 (0.011) & 0.084 (0.009) & 0.084 (0.008) & 0.088 (0.008)\\
augmented & 0.10 & MMLU & 0.098 (0.003) & 0.101 (0.002) & 0.099 (0.002) & 0.099 (0.003) & 0.098 (0.003) & 0.098 (0.002) & 0.098 (0.002)\\
augmented & 0.10 & ARC-C & 0.095 (0.006) & 0.095 (0.006) & 0.094 (0.006) & 0.057 (0.005) & 0.100 (0.008) & 0.040 (0.003) & 0.100 (0.008)\\
augmented & 0.10 & HellaSwag & 0.103 (0.003) & 0.104 (0.002) & 0.102 (0.002) & 0.101 (0.002) & 0.100 (0.003) & 0.096 (0.003) & 0.102 (0.002)\\
augmented & 0.10 & Winogrande & 0.121 (0.008)$^\ast$ & 0.112 (0.005)$^\ast$ & 0.111 (0.007) & 0.116 (0.008) & 0.113 (0.009) & 0.099 (0.007) & 0.120 (0.009)$^\ast$\\
augmented & 0.10 & MBPP & 0.087 (0.011) & 0.093 (0.011) & 0.092 (0.013) & 0.100 (0.013) & 0.108 (0.013) & 0.113 (0.011) & 0.091 (0.009)\\
\midrule
miss & 0.02 & \texttt{ifeval}, $m=10$ & -- & -- & -- & -- & -- & -- & --\\
miss & 0.02 & \texttt{ifeval}, $m=20$ & -- & -- & -- & -- & -- & -- & --\\
miss & 0.02 & \texttt{ifeval}, $m=50$ & 0.037 (0.010) & 0.041 (0.005)$^\ast$ & 0.041 (0.005)$^\ast$ & 0.051 (0.013)$^\ast$ & 0.034 (0.010) & 0.041 (0.003)$^\ast$ & 0.037 (0.009)\\
miss & 0.02 & \texttt{ifeval}, $m=100$ & 0.033 (0.008) & 0.035 (0.006)$^\ast$ & 0.035 (0.006)$^\ast$ & 0.037 (0.005)$^\ast$ & 0.034 (0.009) & 0.033 (0.007) & 0.031 (0.007)\\
miss & 0.02 & MMLU & -- & -- & -- & -- & -- & -- & --\\
miss & 0.02 & ARC-C & 0.019 (0.002) & 0.021 (0.003) & 0.021 (0.003) & 0.020 (0.003) & 0.019 (0.003) & 0.016 (0.002) & 0.018 (0.002)\\
miss & 0.02 & HellaSwag & -- & -- & -- & -- & -- & -- & --\\
miss & 0.02 & Winogrande & 0.023 (0.003) & 0.022 (0.003) & 0.018 (0.004) & 0.020 (0.004) & 0.024 (0.003) & 0.023 (0.002) & 0.020 (0.003)\\
miss & 0.02 & MBPP & -- & -- & -- & -- & -- & -- & --\\
\midrule
miss & 0.05 & \texttt{ifeval}, $m=10$ & -- & -- & -- & -- & -- & -- & --\\
miss & 0.05 & \texttt{ifeval}, $m=20$ & 0.079 (0.019) & 0.070 (0.018) & 0.070 (0.018) & 0.070 (0.018) & 0.073 (0.021) & 0.073 (0.021) & 0.076 (0.016)\\
miss & 0.05 & \texttt{ifeval}, $m=50$ & 0.049 (0.006) & 0.047 (0.007) & 0.046 (0.007) & 0.049 (0.008) & 0.049 (0.006) & 0.051 (0.008) & 0.050 (0.006)\\
miss & 0.05 & \texttt{ifeval}, $m=100$ & 0.057 (0.006) & 0.053 (0.007) & 0.056 (0.007) & 0.058 (0.007) & 0.053 (0.006) & 0.056 (0.005) & 0.055 (0.006)\\
miss & 0.05 & MMLU & 0.051 (0.001) & 0.051 (0.001) & 0.051 (0.001) & 0.050 (0.001) & 0.050 (0.001) & 0.051 (0.001) & 0.051 (0.001)\\
miss & 0.05 & ARC-C & 0.047 (0.004) & 0.048 (0.004) & 0.047 (0.004) & 0.043 (0.003) & 0.047 (0.004) & 0.039 (0.003) & 0.044 (0.004)\\
miss & 0.05 & HellaSwag & 0.051 (0.002) & 0.051 (0.002) & 0.051 (0.002) & 0.050 (0.002) & 0.051 (0.002) & 0.051 (0.001) & 0.051 (0.002)\\
miss & 0.05 & Winogrande & 0.053 (0.005) & 0.054 (0.005) & 0.052 (0.004) & 0.054 (0.005) & 0.054 (0.004) & 0.049 (0.005) & 0.052 (0.007)\\
miss & 0.05 & MBPP & -- & -- & -- & -- & -- & -- & --\\
\midrule
miss & 0.10 & \texttt{ifeval}, $m=10$ & 0.103 (0.009) & 0.102 (0.010) & 0.102 (0.010) & 0.101 (0.010) & 0.101 (0.010) & 0.108 (0.010) & 0.105 (0.012)\\
miss & 0.10 & \texttt{ifeval}, $m=20$ & 0.087 (0.011) & 0.091 (0.009) & 0.090 (0.011) & 0.087 (0.011) & 0.090 (0.008) & 0.092 (0.010) & 0.087 (0.012)\\
miss & 0.10 & \texttt{ifeval}, $m=50$ & 0.093 (0.010) & 0.100 (0.010) & 0.100 (0.011) & 0.102 (0.010) & 0.098 (0.010) & 0.093 (0.009) & 0.095 (0.011)\\
miss & 0.10 & \texttt{ifeval}, $m=100$ & 0.091 (0.009) & 0.091 (0.010) & 0.091 (0.010) & 0.092 (0.010) & 0.090 (0.008) & 0.094 (0.008) & 0.088 (0.008)\\
miss & 0.10 & MMLU & 0.099 (0.002) & 0.100 (0.002) & 0.098 (0.002) & 0.100 (0.002) & 0.098 (0.002) & 0.099 (0.002) & 0.098 (0.002)\\
miss & 0.10 & ARC-C & 0.097 (0.006) & 0.097 (0.006) & 0.097 (0.006) & 0.050 (0.003) & 0.100 (0.008) & 0.040 (0.003) & 0.100 (0.008)\\
miss & 0.10 & HellaSwag & 0.102 (0.002) & 0.101 (0.002) & 0.101 (0.002) & 0.099 (0.002) & 0.101 (0.002) & 0.097 (0.002) & 0.102 (0.002)\\
miss & 0.10 & Winogrande & 0.121 (0.008)$^\ast$ & 0.110 (0.005)$^\ast$ & 0.113 (0.007) & 0.113 (0.008) & 0.113 (0.009) & 0.099 (0.007) & 0.120 (0.009)$^\ast$\\
miss & 0.10 & MBPP & 0.177 (0.014)$^\ast$ & 0.172 (0.009)$^\ast$ & 0.172 (0.009)$^\ast$ & 0.188 (0.009)$^\ast$ & 0.198 (0.019)$^\ast$ & 0.188 (0.024)$^\ast$ & 0.172 (0.009)$^\ast$\\
\bottomrule
\end{tabular}

\end{table}

 \paragraph{Paired Comparisons.}
Table~\ref{tab:app-paired-h} reports paired cost comparisons
for \method{} at $\alpha=0.05$. Table~\ref{tab:app-paired}
reports the corresponding comparisons for \methodF{},
allowing us to assess dependence modeling and LG depth
selection without the effect of validation-based order
selection.

\begin{table}[htb!]
\caption{Paired cost comparisons for \method{} under the
augmented loss at $\alpha=0.05$. We report mean differences
with 95\% $t$-intervals, median differences, Wilcoxon
signed-rank $p$-values, and Holm-adjusted $p$-values.
Costs are measured in calls per query on \texttt{ifeval}
and dollars per 1,000 queries on \mbox{RouterBench}.
Negative differences favor the first method.
Holm adjustment covers the three prespecified RouterEval
pools ($m=10,20,50$) or the five RouterBench tasks;
`--' indicates that only the unadjusted $p$-value is reported.}
\label{tab:app-paired-h}
\centering\small\setlength{\tabcolsep}{3pt}
\begin{tabular}{@{}llcccc@{}}
\toprule
Comparison & Benchmark & Mean difference [95\% CI] & Median & Wilcoxon $p$ & Holm $p$\\
\midrule
\method{} (LG) vs Indep.\ (LG) & \texttt{ifeval}, $m=10$ & 0.13 [-0.38, 0.64] & -0.03 & 0.812 & 1.000\\
\method{} (LG) vs Indep.\ (LG) & \texttt{ifeval}, $m=20$ & 0.05 [-0.54, 0.65] & -0.04 & 0.985 & 1.000\\
\method{} (LG) vs Indep.\ (LG) & \texttt{ifeval}, $m=50$ & -0.63 [-2.41, 1.15] & 0.37 & 0.985 & 1.000\\
\method{} (LG) vs Indep.\ (LG) & \texttt{ifeval}, $m=100$ & -1.13 [-2.76, 0.49] & -0.74 & 0.154 & --\\
\method{} (LG) vs Indep.\ (LG) & MMLU & -0.97 [-1.04, -0.90] & -0.99 & $<0.001$ & $<0.001$\\
\method{} (LG) vs Indep.\ (LG) & ARC-C & -0.02 [-0.03, 0.00] & -0.00 & 0.036 & 0.036\\
\method{} (LG) vs Indep.\ (LG) & HellaSwag & -0.40 [-0.46, -0.34] & -0.36 & $<0.001$ & $<0.001$\\
\method{} (LG) vs Indep.\ (LG) & Winogrande & -0.47 [-0.52, -0.42] & -0.46 & $<0.001$ & $<0.001$\\
\method{} (LG) vs Indep.\ (LG) & MBPP & -1.93 [-3.37, -0.48] & -1.60 & 0.012 & 0.024\\
\midrule
\method{} (LG) vs Counting & \texttt{ifeval}, $m=10$ & 0.08 [-0.35, 0.52] & 0.10 & 0.896 & 0.896\\
\method{} (LG) vs Counting & \texttt{ifeval}, $m=20$ & -0.60 [-1.26, 0.06] & -0.24 & 0.090 & 0.269\\
\method{} (LG) vs Counting & \texttt{ifeval}, $m=50$ & -1.22 [-2.78, 0.33] & -0.50 & 0.154 & 0.307\\
\method{} (LG) vs Counting & \texttt{ifeval}, $m=100$ & 0.50 [-1.03, 2.02] & -0.33 & 0.985 & --\\
\method{} (LG) vs Counting & MMLU & -1.35 [-1.47, -1.24] & -1.32 & $<0.001$ & $<0.001$\\
\method{} (LG) vs Counting & ARC-C & -0.05 [-0.10, 0.00] & -0.03 & 0.001 & 0.001\\
\method{} (LG) vs Counting & HellaSwag & -0.44 [-0.48, -0.40] & -0.45 & $<0.001$ & $<0.001$\\
\method{} (LG) vs Counting & Winogrande & -0.01 [-0.03, 0.01] & -0.01 & 0.070 & 0.070\\
\method{} (LG) vs Counting & MBPP & -3.35 [-4.42, -2.28] & -3.00 & $<0.001$ & $<0.001$\\
\midrule
\method{} (LG) vs CopRoute & \texttt{ifeval}, $m=10$ & 0.16 [-0.13, 0.45] & 0.03 & 0.401 & 1.000\\
\method{} (LG) vs CopRoute & \texttt{ifeval}, $m=20$ & -0.10 [-0.87, 0.67] & 0.11 & 0.756 & 1.000\\
\method{} (LG) vs CopRoute & \texttt{ifeval}, $m=50$ & 0.04 [-0.83, 0.91] & 0.19 & 0.812 & 1.000\\
\method{} (LG) vs CopRoute & \texttt{ifeval}, $m=100$ & -0.32 [-1.92, 1.28] & -0.29 & 0.522 & --\\
\method{} (LG) vs CopRoute & MMLU & -0.42 [-0.50, -0.34] & -0.43 & $<0.001$ & $<0.001$\\
\method{} (LG) vs CopRoute & ARC-C & -0.03 [-0.05, -0.02] & -0.04 & $<0.001$ & 0.001\\
\method{} (LG) vs CopRoute & HellaSwag & -0.45 [-0.50, -0.41] & -0.45 & $<0.001$ & $<0.001$\\
\method{} (LG) vs CopRoute & Winogrande & 0.00 [-0.01, 0.01] & -0.00 & 0.546 & 0.546\\
\method{} (LG) vs CopRoute & MBPP & -1.76 [-3.48, -0.04] & -1.62 & 0.024 & 0.048\\
\midrule
\method{} (LG) vs \methodF{} (LG) & \texttt{ifeval}, $m=10$ & 0.15 [-0.31, 0.62] & 0.00 & 0.865 & 0.865\\
\method{} (LG) vs \methodF{} (LG) & \texttt{ifeval}, $m=20$ & 0.19 [-0.15, 0.52] & 0.00 & 0.415 & 0.831\\
\method{} (LG) vs \methodF{} (LG) & \texttt{ifeval}, $m=50$ & -0.52 [-1.87, 0.82] & 0.00 & 0.193 & 0.579\\
\method{} (LG) vs \methodF{} (LG) & \texttt{ifeval}, $m=100$ & -0.10 [-1.17, 0.96] & 0.00 & 0.879 & --\\
\method{} (LG) vs \methodF{} (LG) & MMLU & -0.03 [-0.06, -0.01] & -0.01 & 0.020 & 0.039\\
\method{} (LG) vs \methodF{} (LG) & ARC-C & 0.00 [-0.01, 0.02] & -0.00 & 0.296 & 0.296\\
\method{} (LG) vs \methodF{} (LG) & HellaSwag & -0.28 [-0.35, -0.22] & -0.28 & $<0.001$ & $<0.001$\\
\method{} (LG) vs \methodF{} (LG) & Winogrande & -0.24 [-0.41, -0.08] & -0.05 & $<0.001$ & $<0.001$\\
\method{} (LG) vs \methodF{} (LG) & MBPP & -1.46 [-2.64, -0.28] & 0.00 & 0.006 & 0.018\\
\midrule
\method{} (LG) vs \method{} (CT) & \texttt{ifeval}, $m=10$ & 0.08 [-0.09, 0.25] & 0.09 & 0.294 & 0.883\\
\method{} (LG) vs \method{} (CT) & \texttt{ifeval}, $m=20$ & 0.03 [-0.18, 0.23] & 0.13 & 0.546 & 1.000\\
\method{} (LG) vs \method{} (CT) & \texttt{ifeval}, $m=50$ & 0.07 [-0.25, 0.38] & 0.08 & 0.812 & 1.000\\
\method{} (LG) vs \method{} (CT) & \texttt{ifeval}, $m=100$ & -0.36 [-0.74, 0.02] & -0.12 & 0.123 & --\\
\method{} (LG) vs \method{} (CT) & MMLU & -0.32 [-0.41, -0.22] & -0.29 & $<0.001$ & $<0.001$\\
\method{} (LG) vs \method{} (CT) & ARC-C & -0.02 [-0.04, -0.01] & -0.02 & 0.007 & 0.011\\
\method{} (LG) vs \method{} (CT) & HellaSwag & -0.53 [-0.61, -0.45] & -0.56 & $<0.001$ & $<0.001$\\
\method{} (LG) vs \method{} (CT) & Winogrande & -0.02 [-0.03, -0.01] & -0.01 & 0.006 & 0.011\\
\method{} (LG) vs \method{} (CT) & MBPP & -3.23 [-4.44, -2.02] & -2.75 & $<0.001$ & $<0.001$\\
\bottomrule
\end{tabular}

\end{table}

\begin{table}[htb!]
\caption{Paired cost comparisons for \methodF{} under the
augmented loss at $\alpha=0.05$, using the same statistical
measures and notation as Table~\ref{tab:app-paired-h}.}
\label{tab:app-paired}
\centering\small\setlength{\tabcolsep}{3pt}
\begin{tabular}{@{}llcccc@{}}
\toprule
Comparison & Benchmark & Mean difference [95\% CI] & Median & Wilcoxon $p$ & Holm $p$\\
\midrule
\methodF{} (LG) vs Indep.\ (LG) & \texttt{ifeval}, $m=10$ & -0.02 [-0.28, 0.23] & -0.04 & 0.296 & 0.887\\
\methodF{} (LG) vs Indep.\ (LG) & \texttt{ifeval}, $m=20$ & -0.13 [-0.64, 0.37] & -0.21 & 0.388 & 0.887\\
\methodF{} (LG) vs Indep.\ (LG) & \texttt{ifeval}, $m=50$ & -0.11 [-1.33, 1.11] & 0.37 & 0.784 & 0.887\\
\methodF{} (LG) vs Indep.\ (LG) & \texttt{ifeval}, $m=100$ & -1.03 [-2.46, 0.40] & -0.92 & 0.133 & --\\
\methodF{} (LG) vs Indep.\ (LG) & MMLU & -0.94 [-1.00, -0.88] & -0.96 & $<0.001$ & $<0.001$\\
\methodF{} (LG) vs Indep.\ (LG) & ARC-C & -0.02 [-0.04, 0.00] & -0.00 & 0.015 & 0.031\\
\methodF{} (LG) vs Indep.\ (LG) & HellaSwag & -0.11 [-0.15, -0.08] & -0.10 & $<0.001$ & $<0.001$\\
\methodF{} (LG) vs Indep.\ (LG) & Winogrande & -0.23 [-0.38, -0.08] & -0.36 & 0.006 & 0.019\\
\methodF{} (LG) vs Indep.\ (LG) & MBPP & -0.46 [-1.69, 0.76] & -0.75 & 0.277 & 0.277\\
\midrule
\methodF{} (LG) vs Counting & \texttt{ifeval}, $m=10$ & -0.07 [-0.39, 0.24] & -0.01 & 0.571 & 0.571\\
\methodF{} (LG) vs Counting & \texttt{ifeval}, $m=20$ & -0.79 [-1.51, -0.07] & -0.36 & 0.019 & 0.058\\
\methodF{} (LG) vs Counting & \texttt{ifeval}, $m=50$ & -0.70 [-1.90, 0.49] & -0.94 & 0.245 & 0.491\\
\methodF{} (LG) vs Counting & \texttt{ifeval}, $m=100$ & 0.60 [-0.97, 2.17] & -0.37 & 0.927 & --\\
\methodF{} (LG) vs Counting & MMLU & -1.32 [-1.44, -1.20] & -1.28 & $<0.001$ & $<0.001$\\
\methodF{} (LG) vs Counting & ARC-C & -0.05 [-0.11, -0.00] & -0.02 & $<0.001$ & $<0.001$\\
\methodF{} (LG) vs Counting & HellaSwag & -0.15 [-0.21, -0.10] & -0.18 & $<0.001$ & $<0.001$\\
\methodF{} (LG) vs Counting & Winogrande & 0.23 [0.06, 0.40] & 0.07 & $<0.001$ & 0.001\\
\methodF{} (LG) vs Counting & MBPP & -1.89 [-3.55, -0.22] & -1.85 & 0.027 & 0.027\\
\midrule
\methodF{} (LG) vs CopRoute & \texttt{ifeval}, $m=10$ & 0.01 [-0.40, 0.42] & 0.04 & 0.812 & 1.000\\
\methodF{} (LG) vs CopRoute & \texttt{ifeval}, $m=20$ & -0.29 [-1.04, 0.46] & -0.06 & 0.430 & 1.000\\
\methodF{} (LG) vs CopRoute & \texttt{ifeval}, $m=50$ & 0.56 [-0.95, 2.08] & 1.04 & 0.452 & 1.000\\
\methodF{} (LG) vs CopRoute & \texttt{ifeval}, $m=100$ & -0.22 [-2.03, 1.60] & -0.79 & 0.729 & --\\
\methodF{} (LG) vs CopRoute & MMLU & -0.39 [-0.49, -0.29] & -0.39 & $<0.001$ & $<0.001$\\
\methodF{} (LG) vs CopRoute & ARC-C & -0.04 [-0.05, -0.03] & -0.04 & $<0.001$ & $<0.001$\\
\methodF{} (LG) vs CopRoute & HellaSwag & -0.17 [-0.23, -0.10] & -0.17 & $<0.001$ & $<0.001$\\
\methodF{} (LG) vs CopRoute & Winogrande & 0.24 [0.08, 0.41] & 0.07 & $<0.001$ & $<0.001$\\
\methodF{} (LG) vs CopRoute & MBPP & -0.30 [-2.75, 2.15] & -0.62 & 0.596 & 0.596\\
\midrule
\methodF{} (LG) vs \methodF{} (CT) & \texttt{ifeval}, $m=10$ & 0.08 [0.02, 0.14] & 0.10 & 0.014 & 0.043\\
\methodF{} (LG) vs \methodF{} (CT) & \texttt{ifeval}, $m=20$ & 0.04 [-0.06, 0.15] & 0.10 & 0.330 & 0.660\\
\methodF{} (LG) vs \methodF{} (CT) & \texttt{ifeval}, $m=50$ & 0.08 [-0.10, 0.26] & 0.10 & 0.349 & 0.660\\
\methodF{} (LG) vs \methodF{} (CT) & \texttt{ifeval}, $m=100$ & 0.14 [-0.10, 0.38] & 0.05 & 0.261 & --\\
\methodF{} (LG) vs \methodF{} (CT) & MMLU & -0.16 [-0.18, -0.15] & -0.17 & $<0.001$ & $<0.001$\\
\methodF{} (LG) vs \methodF{} (CT) & ARC-C & -0.03 [-0.04, -0.02] & -0.02 & $<0.001$ & $<0.001$\\
\methodF{} (LG) vs \methodF{} (CT) & HellaSwag & -0.36 [-0.41, -0.31] & -0.35 & $<0.001$ & $<0.001$\\
\methodF{} (LG) vs \methodF{} (CT) & Winogrande & -0.04 [-0.06, -0.02] & -0.02 & $<0.001$ & $<0.001$\\
\methodF{} (LG) vs \methodF{} (CT) & MBPP & -1.53 [-2.44, -0.62] & -1.49 & 0.003 & 0.003\\
\bottomrule
\end{tabular}

\end{table}

\begin{figure}[htb!]
\centering
\includegraphics[width=\textwidth]{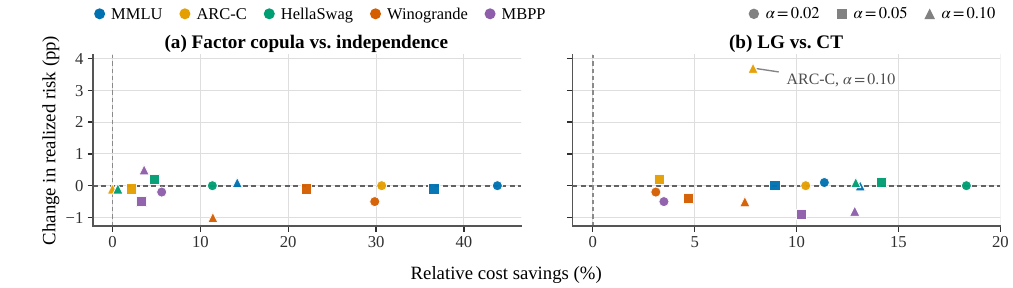}
\caption{Cost--risk ablations on \mbox{RouterBench} (augmented loss), comparing \methodF{} with (a) independence (LG) and (b) \methodF{} (CT). Each panel shows all 15 task--target pairs. Relative cost savings and risk differences (\methodF{} minus comparator, in percentage points) use the reported means in Tables~\ref{tab:app-cost-aug} and~\ref{tab:app-risk}.}
\label{fig:cost-risk-components}
\end{figure}

\paragraph{Component Ablations across Risk Targets.}
Figure~\ref{fig:cost-risk-components} extends the component
comparisons in Table~\ref{tab:components} to all three risk
targets on \mbox{RouterBench}. Both dependence modeling
and LG depth selection yield cost savings in most settings,
while 29 of the 30 realized-risk differences are within
one percentage point. These results support the separate
contributions of the two components across risk targets.

 \paragraph{Permutation Control.}
Table~\ref{tab:app-perm} compares the cost savings of
\methodF{} over independence before and after permuting
the design labels. The permutation criterion is satisfied
in 16 of the 27 task/pool--target pairs, including all
three risk targets on MMLU, Winogrande, and
\texttt{ifeval} with $m=50$. The benefit of learning
dependence is particularly apparent on \texttt{ifeval}
with $m=100$ at $\alpha=0.02$, where permutation reduces
the savings from 17.31 to 5.50 calls per query.
On MBPP, more than half of the savings persist after
permutation at each risk target. Overall, the results
provide supporting evidence for the contribution of
learned dependence to cost reduction.

\begin{table}[htb!]
\caption{Mean cost savings of \methodF{} over independence
under the augmented loss, using original and permuted
design labels. Both methods use the LG rule.
Costs are measured in calls per query on \texttt{ifeval}
and dollars per 1,000 queries on \mbox{RouterBench}.
The criterion is met if the original savings are positive
and the permuted savings are at most one third of the
original savings.}
\label{tab:app-perm}
\centering\small\setlength{\tabcolsep}{4pt}
\begin{tabular}{@{}lccccccccc@{}}
\toprule
 & \multicolumn{3}{c}{$\alpha=0.02$} & \multicolumn{3}{c}{$\alpha=0.05$} & \multicolumn{3}{c}{$\alpha=0.10$}\\
\cmidrule(lr){2-4}\cmidrule(lr){5-7}\cmidrule(lr){8-10}
Benchmark & Original & Permuted & Met & Original & Permuted & Met & Original & Permuted & Met\\
\midrule
\texttt{ifeval}, $m=10$ & 0.45 & 0.24 & no & 0.02 & 0.03 & no & -0.02 & -0.05 & no\\
\texttt{ifeval}, $m=20$ & -0.25 & 0.03 & no & 0.13 & -0.20 & yes & 0.01 & -0.03 & yes\\
\texttt{ifeval}, $m=50$ & 6.48 & 1.72 & yes & 0.11 & -0.40 & yes & 0.17 & -0.04 & yes\\
\texttt{ifeval}, $m=100$ & 17.31 & 5.50 & yes & 1.03 & 0.05 & yes & -0.17 & -0.45 & no\\
MMLU & 1.52 & 0.25 & yes & 0.94 & 0.20 & yes & 0.23 & 0.06 & yes\\
ARC-C & 0.52 & 0.09 & yes & 0.02 & 0.02 & no & -0.00 & -0.00 & no\\
HellaSwag & 0.43 & 0.08 & yes & 0.11 & 0.04 & no & 0.01 & -0.00 & yes\\
Winogrande & 0.41 & 0.04 & yes & 0.23 & 0.04 & yes & 0.07 & 0.02 & yes\\
MBPP & 1.05 & 0.70 & no & 0.46 & 0.24 & no & 0.38 & 0.29 & no\\
\bottomrule
\end{tabular}

\end{table}

\paragraph{Order Selection.}
The validation-based selection adapts the ordering procedure
to different tasks. Under the augmented loss, the
design-fitted order is selected in 85--100\% of repetitions
on Winogrande and in all repetitions on HellaSwag at
$\alpha\leq0.05$. In contrast, both candidate orders are
frequently selected on MMLU and MBPP. On \texttt{ifeval},
the two ordering procedures yield similar costs at
$\alpha=0.05$. With validation-based order selection,
LG remains significantly cheaper than CT on all five
\mbox{RouterBench} tasks (Holm $p\leq0.011$).

The residual dependence diagnostics in Table~\ref{tab:app-gof}
help explain why the preferred order varies across tasks.
In particular, Winogrande has the largest share of residual
correlations exceeding $0.2$ in absolute value, supporting
the use of flexible rather than fixed model ordering.

 \paragraph{Link Family Selection.}
Table~\ref{tab:app-families} reports the validation
log-likelihood, selection frequency, and routing cost
of each link family. The preferred family varies across
tasks: Gaussian links are selected in all 20 repetitions
on ARC-Challenge, whereas Clayton links are selected in
16 repetitions on HellaSwag. At $\alpha=0.05$, the
differences in mean costs between the three families
are at most $0.55$ calls on \texttt{ifeval} and \$0.30
per 1,000 queries on \mbox{RouterBench}.

\begin{table}[htbp]
\caption{Comparison of link copula families: mean validation
log-likelihood, selection frequencies over 20 repetitions,
and mean routing costs under the LG rule at $\alpha=0.05$
for the augmented loss. Standard errors are given in
parentheses.}
\label{tab:app-families}
\centering\small\setlength{\tabcolsep}{4pt}
\begin{tabular}{@{}lccccccccc@{}}
\toprule
 & \multicolumn{4}{c}{Validation log-likelihood} & Chosen & \multicolumn{3}{c}{Cost, LG, $\alpha=0.05$}\\
\cmidrule(lr){2-5}\cmidrule(lr){7-9}
Benchmark & Indep. & Gaussian & Clayton & surv.\ Gumbel & G / C / sG & Gaussian & Clayton & surv.\ Gumbel\\
\midrule
\texttt{ifeval}, $m=10$ & -469.3 & -400.9 & -404.4 & -400.9 & 13/1/6 & 3.59 (0.28) & 3.46 (0.25) & 3.54 (0.27)\\
\texttt{ifeval}, $m=20$ & -920.8 & -762.0 & -769.9 & -761.3 & 5/0/15 & 4.50 (0.34) & 4.50 (0.34) & 4.47 (0.33)\\
\texttt{ifeval}, $m=50$ & -2339.4 & -1837.4 & -1871.6 & -1835.6 & 7/0/13 & 8.32 (0.88) & 8.81 (0.98) & 8.27 (0.92)\\
\texttt{ifeval}, $m=100$ & -4680.0 & -3591.7 & -3664.0 & -3586.1 & 7/0/13 & 8.32 (1.02) & 8.13 (1.07) & 8.05 (0.98)\\
MMLU & -11623.3 & -9490.4 & -9539.6 & -9496.1 & 12/0/8 & 1.64 (0.01) & 1.62 (0.01) & 1.62 (0.01)\\
ARC-C & -1173.6 & -966.9 & -977.0 & -972.5 & 20/0/0 & 0.89 (0.01) & 0.89 (0.01) & 0.89 (0.01)\\
HellaSwag & -10264.5 & -9037.0 & -8941.6 & -8953.8 & 0/16/4 & 2.32 (0.03) & 2.18 (0.03) & 2.23 (0.03)\\
Winogrande & -1390.3 & -1291.4 & -1293.9 & -1295.1 & 14/5/1 & 0.75 (0.06) & 0.86 (0.08) & 0.83 (0.08)\\
MBPP & -470.0 & -351.4 & -353.3 & -351.3 & 10/4/6 & 13.31 (0.66) & 13.50 (0.74) & 13.60 (0.78)\\
\bottomrule
\end{tabular}

\end{table}

\paragraph{Joint Failure Estimation.}
Table~\ref{tab:app-gof} compares the estimated and observed
joint failure probabilities for the selected pairs and
triples. On \mbox{RouterBench}, the factor copulas
substantially reduce the estimation errors for triples
on four tasks, with a smaller improvement on Winogrande.
On \texttt{ifeval}, the deviations are generally between
$0.05$ and $0.07$, and the diagnostics do not clearly
distinguish the link families.
\begin{table}[htb!]
\caption{Goodness-of-fit diagnostics on the validation
sample: mean absolute deviations between observed and
estimated joint failure probabilities for selected pairs
and triples, and residual dependence diagnostics for
the selected link family.}
\label{tab:app-gof}
\centering\small
\begin{tabular}{@{}lcccccccccc@{}}
\toprule
 & \multicolumn{4}{c}{Triples} & \multicolumn{4}{c}{Pairs} & \multicolumn{2}{c}{Residual correlation}\\
\cmidrule(lr){2-5}\cmidrule(lr){6-9}\cmidrule(lr){10-11}
Benchmark & Indep. & Gaussian & Clayton & surv.\ Gumbel & Indep. & Gaussian & Clayton & surv.\ Gumbel & median $|r|$ & share $|r|>0.2$\\
\midrule
\texttt{ifeval}, $m=10$ & 0.057 & 0.061 & 0.064 & 0.063 & 0.053 & 0.068 & 0.067 & 0.068 & 0.11 & 0.22\\
\texttt{ifeval}, $m=20$ & 0.065 & 0.057 & 0.057 & 0.057 & 0.056 & 0.063 & 0.064 & 0.064 & 0.10 & 0.17\\
\texttt{ifeval}, $m=50$ & 0.070 & 0.064 & 0.062 & 0.064 & 0.060 & 0.065 & 0.064 & 0.065 & 0.11 & 0.20\\
\texttt{ifeval}, $m=100$ & 0.070 & 0.064 & 0.062 & 0.064 & 0.053 & 0.053 & 0.052 & 0.053 & 0.14 & 0.34\\
MMLU & 0.078 & 0.019 & 0.019 & 0.018 & 0.052 & 0.019 & 0.020 & 0.019 & 0.06 & 0.08\\
ARC-C & 0.044 & 0.015 & 0.015 & 0.014 & 0.046 & 0.022 & 0.022 & 0.021 & 0.09 & 0.15\\
HellaSwag & 0.062 & 0.033 & 0.027 & 0.029 & 0.048 & 0.033 & 0.031 & 0.031 & 0.09 & 0.18\\
Winogrande & 0.050 & 0.045 & 0.045 & 0.046 & 0.064 & 0.058 & 0.058 & 0.058 & 0.16 & 0.44\\
MBPP & 0.146 & 0.052 & 0.051 & 0.051 & 0.097 & 0.057 & 0.056 & 0.056 & 0.13 & 0.28\\
\bottomrule
\end{tabular}

\end{table}
The residual correlations in Table~\ref{tab:app-gof}
provide information about the adequacy of the one-factor
structure. The proportion of absolute residual correlations
exceeding $0.2$ ranges from $8\%$ on MMLU to $44\%$ on
Winogrande. The substantial residual dependence on
Winogrande helps explain the benefit of allowing
alternative model orderings in \method{}.

\begin{figure}[htb!]
\centering
\resultfigure{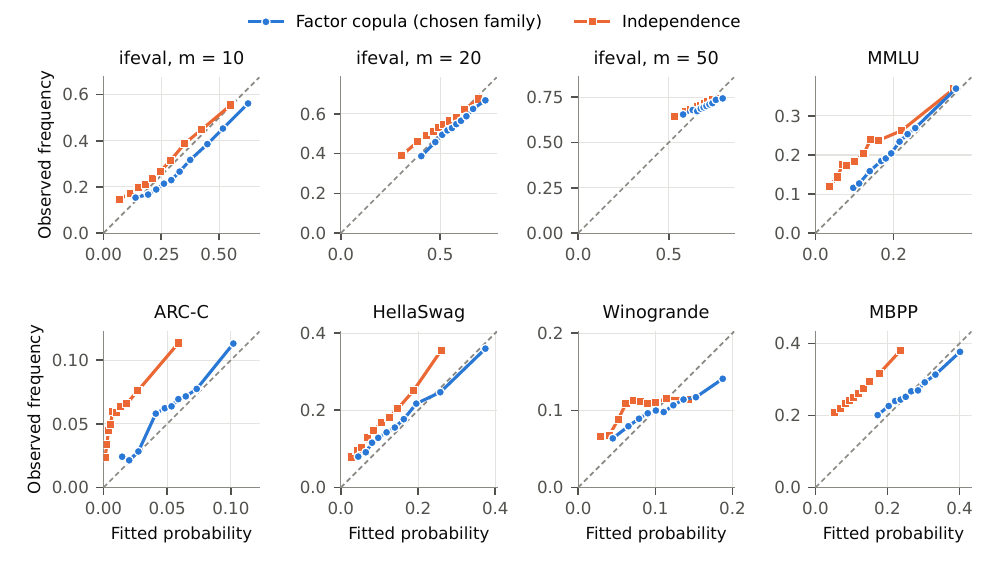}
\caption{Observed versus estimated triple-failure
probabilities on the validation sample, pooled over
20 repetitions and averaged within deciles of the
estimated probabilities. The dashed line represents
perfect agreement.}
\label{fig:calib}
\end{figure}

Figure~\ref{fig:calib} illustrates these differences.
Independence tends to underestimate triple-failure
probabilities on \mbox{RouterBench}, whereas the factor
copula produces estimates closer to the observed frequencies. 

\paragraph{Fitting Diagnostics.}
Table~\ref{tab:app-fit} summarizes the fitted dependence
parameters, selected penalty weights, and number of
EM iterations. For the selected family and penalty, the reported fits
require 9--62 EM iterations.
Across all 3{,}240 fits, including the permutation
experiments, the numerical penalized log-likelihood
is nondecreasing except for one decrease of $0.003$
nats, within the numerical optimization tolerance.

The selected penalty varies across tasks, with the
largest penalty selected in 18 of the 20 repetitions
on MBPP. The estimated dependence structures also
vary substantially across tasks. For example, the
median lower-tail dependence coefficient is $0.58$
on \texttt{ifeval} with $m=20$, while its 90\% quantile
reaches $0.97$ on HellaSwag. These findings illustrate
the flexibility of the factor copula in representing
different dependence structures.

\begin{table}[htb!]
\caption{Fitting diagnostics for the selected link family
and penalty: ranges of EM iterations, penalty selection
frequencies, and the 10\%, 50\%, and 90\% quantiles of
Kendall's $\tau_j$ and lower-tail dependence coefficients
across models (median over 20 repetitions).}
\label{tab:app-fit}
\centering\small
\setlength{\tabcolsep}{4pt}
\begin{tabular}{@{}lcccccccc@{}}
\toprule
 & EM & Penalty $\omega$
 & \multicolumn{3}{c}{Kendall's $\tau_j$}
 & \multicolumn{3}{c}{Lower-tail dependence}\\
\cmidrule(lr){4-6}\cmidrule(lr){7-9}
Benchmark & Iterations & 0 / 10 / 100
 & 10\% & 50\% & 90\% & 10\% & 50\% & 90\%\\
\midrule
\texttt{ifeval}, $m=10$  & 10--28 & 3/8/9  & 0.35 & 0.47 & 0.60 & 0.00 & 0.00 & 0.00\\
\texttt{ifeval}, $m=20$  & 9--21  & 6/6/8  & 0.36 & 0.49 & 0.60 & 0.41 & 0.58 & 0.67\\
\texttt{ifeval}, $m=50$  & 12--26 & 5/5/10 & 0.35 & 0.47 & 0.58 & 0.42 & 0.55 & 0.64\\
\texttt{ifeval}, $m=100$ & 12--34 & 2/8/10 & 0.31 & 0.46 & 0.56 & 0.38 & 0.53 & 0.64\\
MMLU                    & 11--15 & 10/7/3 & 0.13 & 0.51 & 0.64 & 0.00 & 0.00 & 0.00\\
ARC-C                   & 11--15 & 8/6/6  & 0.24 & 0.54 & 0.66 & 0.00 & 0.00 & 0.00\\
HellaSwag               & 16--27 & 8/4/8  & 0.16 & 0.25 & 0.93 & 0.17 & 0.35 & 0.97\\
Winogrande              & 20--62 & 7/9/4  & 0.00 & 0.28 & 0.62 & 0.00 & 0.00 & 0.00\\
MBPP                    & 13--24 & 0/2/18 & 0.57 & 0.61 & 0.65 & 0.31 & 0.33 & 0.34\\
\bottomrule
\end{tabular}
\end{table}

 \paragraph{Comparison with RACER.}
Table~\ref{tab:app-paired-racer} reports the post hoc
paired comparisons between \method{} and \mbox{RACER-G}.
At $\alpha=0.05$, \method{} achieves significantly lower
costs on every model pool and task, with cost reductions
in 18--20 of the 20 repetitions. Across all three risk
targets under the augmented loss, the differences are
significant in all 27 task/pool--target pairs after Holm
adjustment. Under the miss loss, the cost reductions
are significant in 14 of the 20 settings with reported
costs.

\begin{table}[htb!]
\caption{Post hoc paired cost comparisons between
\method{} and \mbox{RACER-G} under the augmented loss
at $\alpha=0.05$. We report mean differences with 95\%
$t$-intervals, relative cost differences, and Holm-adjusted
Wilcoxon signed-rank $p$-values. Negative differences
favor \method{}. Costs are measured in calls per query
on \texttt{ifeval} and dollars per 1,000 queries on
\mbox{RouterBench}. $^\ast$Unadjusted $p$-value for
$m=100$; adjustment across all four pool sizes also
gives $p<0.001$.}
\label{tab:app-paired-racer}
\centering\small
\setlength{\tabcolsep}{4pt}
\begin{tabular}{@{}lccc@{}}
\toprule
Benchmark & Mean difference [95\% CI] & Relative difference & Holm $p$\\
\midrule
\texttt{ifeval}, $m=10$  & $-1.67$ [$-2.29$, $-1.05$]   & $-31\%$ & $<0.001$\\
\texttt{ifeval}, $m=20$  & $-5.28$ [$-6.55$, $-4.02$]   & $-53\%$ & $<0.001$\\
\texttt{ifeval}, $m=50$  & $-11.09$ [$-15.41$, $-6.77$] & $-59\%$ & $<0.001$\\
\texttt{ifeval}, $m=100$ & $-13.39$ [$-20.21$, $-6.57$] & $-61\%$ & $<0.001^\ast$\\
MMLU       & $-2.57$ [$-2.60$, $-2.54$]   & $-62\%$ & $<0.001$\\
ARC-C      & $-0.21$ [$-0.36$, $-0.06$]   & $-19\%$ & $<0.001$\\
HellaSwag  & $-1.95$ [$-2.13$, $-1.77$]   & $-51\%$ & $<0.001$\\
Winogrande & $-0.69$ [$-0.74$, $-0.64$]   & $-55\%$ & $<0.001$\\
MBPP       & $-9.40$ [$-10.46$, $-8.34$]  & $-44\%$ & $<0.001$\\
\bottomrule
\end{tabular}
\end{table}

\newpage

 \subsection{Price-Aware Ordering and Answer Quality}
\label{app:price}

We conduct additional post hoc comparisons on
\mbox{RouterBench} using the same fitted router,
dependence model, and data splits.

\paragraph{Price-Aware Ordering.}
The LG rule accounts for model costs when selecting
the depth of a candidate sequence. We examine whether
accounting for costs during model ordering provides
additional benefits. Specifically, we compare the
factor-based greedy order with a price-aware order
that adds the model maximizing
\[
 \frac{\widehat\Delta_j(S)}{\widehat c_j(x)}.
\]
Both orders start with the router's top-ranked model
and use the same joint failure estimates.

Table~\ref{tab:app-cost-ablation} compares the two
orders under LG and CT at $\alpha=0.05$. Price-aware
ordering reduces mean LG cost on four of the five tasks,
with a tie on ARC-C at the reported precision.
It also reduces mean CT cost on all five tasks.
Along the price-aware order, LG further reduces
mean cost relative to CT on all five tasks.
These results illustrate the complementary benefits
of cost-sensitive ordering and cost-aware depth
selection at this risk target.

\begin{table}[htb!]
\caption{Mean test costs in dollars per 1,000 queries
under the augmented loss at $\alpha=0.05$, with standard
errors in parentheses. Both model orders start with the
router's top-ranked model.}
\label{tab:app-cost-ablation}
\centering\small
\setlength{\tabcolsep}{4pt}
\begin{tabular}{@{}lcccc@{}}
\toprule
& \multicolumn{2}{c}{Factor order}
& \multicolumn{2}{c}{Price-aware order}\\
\cmidrule(lr){2-3}\cmidrule(lr){4-5}
Task & CT & LG & CT & LG\\
\midrule
MMLU       & 1.79 (0.01)  & 1.63 (0.01)  & 1.55 (0.01) & 1.52 (0.01)\\
ARC-C      & 0.92 (0.01)  & 0.89 (0.01)  & 0.90 (0.01) & 0.89 (0.01)\\
HellaSwag  & 2.54 (0.02)  & 2.18 (0.03)  & 1.80 (0.02) & 1.78 (0.02)\\
Winogrande & 0.85 (0.08)  & 0.81 (0.08)  & 0.55 (0.01) & 0.54 (0.01)\\
MBPP       & 14.97 (0.65) & 13.44 (0.71) & 7.91 (0.49) & 7.77 (0.52)\\
\bottomrule
\end{tabular}
\end{table}

\paragraph{Cost and Returned-Answer Accuracy.}
The calibrated loss measures whether a selected set
contains a correct answer, rather than whether that
answer is returned to the user. This distinction
motivates retaining the router's top-ranked model
in \method{}.

To examine this design choice, we consider an alternative
price-aware variant of \method{} that does not require
the top-ranked model to be called. Its two candidate
orders start from the empty set: a greedy order based
on estimated risk reduction per dollar, and the
cost-weighted order of CopRoute. We also compare with
the released cost-weighted CopRoute policy.

\begin{table}[htb!]
\caption{Comparison of inference cost, model calls, set
coverage, and returned-answer accuracy at $\alpha=0.05$
under the augmented loss. Cost is measured in dollars
per 1,000 queries. Coverage is the percentage of queries
with at least one correct model in the selected set,
and answer accuracy is obtained by returning the answer
with the highest router-estimated accuracy.
Price-aware FR denotes the empty-start variant of
\method{}. CW CopRoute denotes cost-weighted CopRoute.}
\label{tab:app-answers}
\centering\small
\setlength{\tabcolsep}{4pt}
\begin{tabular}{@{}llrrrr@{}}
\toprule
Task & Policy & Cost & Calls & Coverage (\%) & Accuracy (\%)\\
\midrule
MMLU & \method{}      & 1.60 & 4.0 & 90.5 & 80.3\\
     & Price-aware FR & 0.49 & 5.5 & 90.4 & 67.3\\
     & CW CopRoute    & 0.72 & 5.0 & 90.5 & 69.7\\
\midrule
ARC-C & \method{}      & 0.90 & 1.1 & 94.4 & 94.1\\
      & Price-aware FR & 0.15 & 3.7 & 93.9 & 83.7\\
      & CW CopRoute    & 0.16 & 3.8 & 94.5 & 84.1\\
\midrule
HellaSwag & \method{}      & 1.89 & 2.7 & 92.5 & 83.3\\
          & Price-aware FR & 0.54 & 4.0 & 92.6 & 77.4\\
          & CW CopRoute    & 0.56 & 4.0 & 92.7 & 77.4\\
\midrule
Winogrande & \method{}      & 0.57 & 2.7 & 94.6 & 79.1\\
           & Price-aware FR & 0.07 & 3.0 & 94.8 & 50.7\\
           & CW CopRoute    & 0.06 & 2.8 & 94.7 & 50.9\\
\midrule
MBPP & \method{}      & 11.98 & 4.4 & 80.0 & 63.2\\
     & Price-aware FR & 3.18  & 6.2 & 80.7 & 61.4\\
     & CW CopRoute    & 3.59  & 6.1 & 81.0 & 61.3\\
\bottomrule
\end{tabular}
\end{table}

Table~\ref{tab:app-answers} shows that the price-aware
policies achieve comparable set coverage at considerably
lower costs by calling more inexpensive models.
However, when the returned answer is chosen according
to the highest router-estimated accuracy, \method{}
achieves higher accuracy than both price-aware policies
on all five tasks. In particular, its returned-answer
accuracy exceeds that of cost-weighted CopRoute by
1.9--28.2 percentage points.

These results support retaining the router's top-ranked
model when constructing candidate sets. Without an
effective procedure for identifying correct answers
within a set, minimizing cost subject to set coverage
alone may lead to lower returned-answer accuracy.

\end{document}